\documentclass{l4dc2027}

\title[LyapEvolve]{LyapEvolve: Recursive LLM Self-Improvement via Feedback Prompting for Lyapunov-Based Control Synthesis}
\usepackage{times}
\usepackage{times}
\usepackage{comment}
\usepackage{appendix}
\usepackage{bm}
\usepackage{graphicx}
\usepackage{booktabs}
\usepackage{adjustbox}
\usepackage{multirow} 
\usepackage{enumitem}

\usepackage{fancyvrb}
\usepackage{tcolorbox}
\tcbuselibrary{skins,breakable,raster}
\usepackage{booktabs,calc}
\usepackage{hyperref}
\newlength{\promptcolw}
\definecolor{pnavy}{HTML}{203864}     
\definecolor{pgreen}{HTML}{385723}
\definecolor{porange}{HTML}{C55A11}
\definecolor{pnote}{HTML}{7F7F7F}
\DefineVerbatimEnvironment{PromptVerbatim}{Verbatim}{fontsize=\fontsize{7}{8.4}\selectfont, commandchars=\\\{\}}
\newcommand{\phead}[1]{\textcolor{pnavy}{\textbf{#1}}}
\newcommand{\pnote}[1]{\textcolor{pnote}{\textit{#1}}}

\newcommand{\pRho}{\ensuremath{\rho}}
\newcommand{\pRhoHat}{\ensuremath{\hat{\rho}}}
\newcommand{\pRhoStar}{\ensuremath{\rho^\star}}
\newcommand{\pKappa}{\ensuremath{\kappa}}
\newcommand{\pDom}{\ensuremath{\mathcal{D}}}
\newcommand{\pSet}{\ensuremath{\mathcal{S}_\rho}}
\newcommand{\pSetHat}{\ensuremath{\mathcal{S}_{\hat{\rho}}}}
\newcommand{\pSetStar}{\ensuremath{\mathcal{S}_{\rho^\star}}}
\newtcolorbox[auto counter, number within=section]{promptbox}[3][]{%
  enhanced, breakable, colframe=#2, colback=#2!3!white, colbacktitle=#2, coltitle=white,
  fonttitle=\bfseries\small, title={Prompt~\thetcbcounter: #3}, boxrule=0.6pt, arc=1.5pt,
  left=4pt, right=4pt, top=3pt, bottom=3pt, toptitle=1pt, bottomtitle=1pt, before skip=8pt, after skip=8pt, #1}
\newtcolorbox{taskbox}[2][]{%
  enhanced, colframe=#2, colback=#2!3!white, colbacktitle=#2, coltitle=white,
  fonttitle=\bfseries\small, boxrule=0.6pt, arc=1.5pt, left=4pt, right=4pt, top=3pt, bottom=3pt,
  toptitle=1pt, bottomtitle=1pt, #1}
\ifdefined\DeclareUnicodeCharacter
  \DeclareUnicodeCharacter{2081}{\textsubscript{1}}
  \DeclareUnicodeCharacter{2082}{\textsubscript{2}}
  \DeclareUnicodeCharacter{2076}{\textsuperscript{6}}
  \DeclareUnicodeCharacter{00B1}{\ensuremath{\pm}}
\fi
\newcommand{\llmname}{Qwen3.8-27B}

\makeatletter
\NewDocumentCommand{\tightcaption}{O{4pt} O{0pt}}{%
  \long\def\@makecaption##1##2{%
    \vskip #1\relax
    \setbox\@tempboxa\hbox{##1: ##2}%
    \ifdim\wd\@tempboxa>\hsize
      \begin{list}{##1:}{\settowidth{\labelwidth}{##1:}%
        \setlength{\leftmargin}{\labelwidth}\addtolength{\leftmargin}{\labelsep}%
        \setlength{\topsep}{0pt}\setlength{\partopsep}{0pt}}%
      \item ##2\end{list}\par
    \else
      \hbox to\hsize{\hfil\box\@tempboxa\hfil}\par
    \fi
    \vskip #2\relax}}
\makeatother

\coltauthor{
{\Name{Haohan Zou}
\Email{hazou@ucsd.edu}\\
 \Name{Xiyuan Zhang} 
 \Email{xiz105@ucsd.edu}\\
 \Name{Jorge I. Poveda}
 \Email{poveda@ucsd.edu}\\
 \Name{Yuanyuan Shi}
 \Email{yyshi@ucsd.edu}\\
 \addr Department of Electrical and Computer Engineering, University of California, San Diego}
\vspace{-0.4cm}}

\begin{document}

\maketitle
\thispagestyle{empty}

\begin{abstract}%
Synthesizing Lyapunov functions and stabilizing controllers that maximize certified regions of attraction (ROAs) remains a fundamental challenge in nonlinear control. Existing methods often suffer from limited interpretability and high verification costs or struggle to generalize across nonlinear dynamics. We propose \textit{LyapEvolve}, a verification-guided adaptive framework that leverages recursive self-improvement (RSI) with large language models (LLMs) to jointly synthesize analytical Lyapunov functions and stabilizing controllers for continuous-time, discrete-time, and hybrid systems. LyapEvolve iteratively generates certificate–controller pairs from an LLM proposer, employs a hierarchical evaluator to falsify, refine, and formally verify them, and uses feedback-based prompting with an adaptive archive to feed verification diagnostics back into subsequent prompts, progressively enlarging certified ROAs. Across 20 nonlinear systems, LyapEvolve improves the certified ROA region over representative baselines by 314\%, 41\%, and 200\% on average for continuous-time, discrete-time, and hybrid systems, respectively. Notably, on an 8D LiDAR-based output-feedback quadrotor, it certifies a $2.4\times$ larger ROA with $10.3\times$ faster formal verification. For 7D vehicle tracking under arbitrary road-friction switching, it discovers, to our knowledge, the first formally certified mode-independent stabilizing controller, providing guarantees absent from prior learning-based approaches.

\end{abstract}

\begin{keywords}%
  Lyapunov stability, region of attraction, large language models, recursive self-improvement
\end{keywords}

\section{Introduction}
Lyapunov functions are fundamental tools for stability analysis and controller design~\citep{khalil2002nonlinear}. For nonlinear dynamical systems, a Lyapunov function certifies local asymptotic stability within a region of attraction, defining the set of initial conditions from which closed-loop trajectories are guaranteed to converge to the origin. However, constructing Lyapunov functions for complex nonlinear dynamics has long been considered more of an art than a science, requiring trial and error with extensive domain expertise and insights. 

This long-standing bottleneck has driven computational methods for Lyapunov function construction. Classical approaches such as sum-of-squares (SOS) optimization~\citep{papachristodoulou2005tutorial,
papachristodoulou2005analysis, ahmadi2016some, dai2023convex} formulate certificate synthesis as polynomial optimization. While effective for polynomial dynamics, these methods rely on predefined polynomial basis functions and become computationally expensive for complex non-polynomial systems. Recent neural Lyapunov methods~\citep{NEURIPS2019_2647c1db,zhou2022neural,yang2024lyapunovstable,li2025twostage,shi2024ctbab} parameterize Lyapunov certificates and control policies using neural networks, enabling expressive certificate and controller synthesis. However, the neural representations lack mathematical interpretability and incur substantial formal verification costs due to complex network architectures. Alternatively, analytical methods based on
symbolic transformers~\citep{alfarano2024global,zou2025analytical} search for interpretable symbolic Lyapunov functions that facilitate efficient verification. Nevertheless, their predefined symbolic vocabularies and specialized training procedures can limit generalization to diverse nonlinear dynamics.

Recent advances in large language models offer a promising opportunity to address these challenges. LLM-driven recursive self-improvement  frameworks, such as FunSearch \citep{romera2024mathematical} and AlphaEvolve~\citep{novikov2025alphaevolve}, have demonstrated remarkable capabilities in mathematical and algorithmic discovery, including novel cap-set constructions in extremal combinatorics and faster matrix multiplication algorithms. By coupling LLM-based generation with automated evaluation and adaptive search, these frameworks iteratively improve promising solutions while balancing structural exploration and exploitation. This paradigm is particularly suited to Lyapunov function synthesis, where constructing analytical certificates and controllers requires mathematical reasoning, structural exploration, and iterative refinement. Much like human researchers, LLMs can explore diverse symbolic structures and leverage verification feedback to refine promising candidates, enabling progressive discovery of analytical certificates with larger certified ROAs.

Motivated by these insights, we introduce \emph{LyapEvolve}, an LLM-driven RSI framework for jointly synthesizing analytical Lyapunov functions and stabilizing controllers to maximize certified ROAs. In each iteration of LyapEvolve's search loop, an LLM proposer explores diverse symbolic structures for Lyapunov functions and controllers, a hierarchical evaluator integrates numerical falsification, coefficient refinement, and $\alpha,\beta$-CROWN formal verification~\citep{xu2020automatic,wang2021betacrown} to evaluate and certify candidates efficiently, and an adaptive archive feeds verification diagnostics back into structured prompts, guiding subsequent iterations toward better solutions via exploitation and exploration. Our main contributions are summarized as follows:
\begin{itemize}[parsep=2pt]
\item We propose \emph{LyapEvolve}, a verification-guided adaptive framework that jointly synthesizes analytical Lyapunov functions and stabilizing controllers across continuous-time, discrete-time, and hybrid systems, with the objective of maximizing certified ROAs.
\item We develop a hierarchical evaluator that combines numerical falsification, coefficient refinement, and formal verification, together with a verification-guided adaptive search that feeds verification diagnostics back to the LLM for recursive self-improvement.
\item We demonstrate the effectiveness and generality of LyapEvolve across 20 nonlinear systems, where it improves the certified ROA region over representative baselines by 314\%, 41\%, and 200\% on average for continuous-time, discrete-time, and hybrid systems, respectively. It also scales formal verification to complex dynamics, certifying a $2.4\times$ larger ROA with $10.3\times$ faster verification on an 8D LiDAR-based output-feedback quadrotor, and discovers, to our knowledge, the first formally certified mode-independent stabilizing controller for 7D vehicle tracking under arbitrary road-friction switching.
\end{itemize}

\section{Literature Review}
\subsection{Learning-based Lyapunov Function Construction}
Neural Lyapunov methods parameterize Lyapunov functions and control policies using neural networks, enabling expressive nonlinear certificates and controllers without prescribed analytical forms. Early works~\citep{NEURIPS2019_2647c1db,zhou2022neural} developed counterexample-guided neural Lyapunov learning frameworks, employing the SMT solver \textit{dReal}~\citep{gao2013dreal} to verify Lyapunov conditions and guide learning through counterexample feedback. Subsequent works extended neural Lyapunov methods to discrete-time~\citep{wu2023neural} and state-dependent switched systems~\citep{huang2025stability}. To enlarge certified ROAs, \citet{yang2024lyapunovstable} and \citet{shi2024ctbab} integrated GPU-accelerated $\alpha,\beta$-CROWN verification~\citep{xu2020automatic,wang2021betacrown} into neural controller synthesis, while \citet{li2025twostage} employed Zubov-based sampling and iterative domain expansion. 

Despite their expressiveness, neural certificates often suffer from limited interpretability and costly formal verification. Analytical Lyapunov functions preserve symbolic interpretability and facilitate verification. \citet{feng2024combining} applied symbolic regression to distill learned neural certificates, while \citet{alfarano2024global,zou2025analytical} developed symbolic transformer-based methods for analytical Lyapunov function discovery. However, these methods rely on predefined symbolic vocabularies or task-specific training, limiting their adaptability to diverse nonlinear dynamics.

\subsection{LLM Recursive Self-improvement for Automated Discovery}
Recent LLM-driven RSI methods couple LLM-based generation with automated evaluation and adaptive search to iteratively refine and improve generated solutions. FunSearch~\citep{romera2024mathematical} and AlphaEvolve~\citep{novikov2025alphaevolve} first demonstrated this paradigm in mathematical and algorithmic discovery, while subsequent methods further improved search efficiency~\citep{lange2026shinkaevolve} and introduced test-time reinforcement learning~\citep{wang2025thetaevolve, yuksekgonul2026learning} to adapt the LLM's parameters using task-specific evaluation rewards. 

Closely related to our work, the concurrent LLM2Cert~\citep{cao2026llm2cert} synthesizes various certificate functions and controllers via LLM generation, recursive refinement, and SMT/Lean verification. LyapEvolve differs from LLM2Cert in three key aspects. First, while LLM2Cert seeks Lyapunov functions and controllers satisfying the stability conditions on prescribed regions, LyapEvolve explicitly maximizes the certified ROA through its verification-guided search loop. Second, LyapEvolve supports continuous-time, discrete-time, and hybrid systems, including time-dependent, state-dependent, and arbitrary switching. Third, LLM2Cert relies on frontier-model API calls, whereas LyapEvolve's open-weight LLM backbone enables online test-time reinforcement learning, supporting both context-based adaptation and direct model-weight updates for task-specific certificate and stabilizing controller discovery beyond inference-time adaptive search.

\section{Preliminaries}
\label{sec:preliminaries}
We consider three classes of nonlinear controlled dynamical systems: continuous-time, discrete-time, and hybrid systems (which encompass both). The objective is to design a feedback controller and a Lyapunov certificate that establish asymptotic stability while maximizing the certified ROA.

\paragraph{Continuous-time and Discrete-time Systems:}
Consider a state-feedback policy $\pi:\mathcal D\to\mathcal U\subseteq\mathbb R^m$, where $\mathcal D\subseteq\mathbb R^n$ is the domain of interest containing the origin. The continuous-time (CT) and discrete-time (DT) closed-loop dynamics with state $x\in\mathbb{R}^n$ are given by
\begin{equation}
\label{eq:dynamics}
\text{CT: } \; \dot x(t)=f_\pi(x(t)):=f(x(t),\pi(x(t))),~~~
\text{DT: } \; x(t+1)=g_\pi(x(t)):=g(x(t),\pi(x(t))),
\end{equation}
where $\dot{x}(t)=\frac{dx(t)}{dt}$. Solutions $t\mapsto x(t)$ are defined on $\mathbb R_{\ge0}$ for CT and on $\mathbb Z_{\ge0}$ for DT. For brevity, we henceforth suppress the explicit time dependence in the dynamics \eqref{eq:dynamics} and their solutions. We assume that $f_\pi$ and $g_\pi$ are continuous, and the origin $x=0$ is an equilibrium point for both systems, i.e., $f_\pi(0)=g_\pi(0)=0$.  The following material is adapted from \cite{bookHDS}.

\begin{definition}[Asymptotic Stability and Region of Attraction]
\label{def:roa}
The origin $x=0$ is said to be \emph{locally asymptotically stable} for \eqref{eq:dynamics} if it is Lyapunov stable and attractive. That is, for every $\epsilon>0$, there exists $\delta>0$ such that $\|x_0\|<\delta$ implies that all solutions $x$ satisfy: $\|x(t)\|<\epsilon$ for all $t\geq0$ and $\underset{t \to \infty}\lim\|x(t)\| = 0$. When $x=0$ is asymptotically stable, its \emph{region of attraction} $\mathcal R$ is given by all the initial states $x_0$ for which all solutions $x$ are bounded and converge to the origin. 
\end{definition}
\begin{theorem}[Lyapunov Stability]
\label{thm:lyap_ct_dt}
Let $V: \mathcal{D} \to \mathbb{R}$, with $V(0)=0$. Suppose that for all $x\in\mathcal D\setminus\{0\}$ the following holds: (a) $V(x)>0$, and (b) $L_{f_{\pi}}  V(x) = \nabla V(x)^\top f_\pi(x)<0$ for CT, or $\Delta_{g_\pi} V(x) = V(g_\pi(x))-V(x)<0$ for DT. Then, the origin $x=0$ is locally asymptotically stable.
\end{theorem}
Since $\mathcal R$ is hard to characterize exactly, we construct an inner approximation using Lyapunov functions. For $\rho>0$ and a compact set $\mathcal D\subseteq\mathbb R^n$ containing the origin, define $\mathcal S_\rho:=\{x\in\mathcal D:V(x)\leq\rho\}$. Proposition~\ref{prop:roa}, proved in Appendix~\ref{proof~3}, provides sufficient conditions to guarantee $\mathcal S_\rho\subseteq\mathcal R$.

\begin{proposition}
\label{prop:roa}
Let $\mathcal D=\prod_{i=1}^n[\underline d_i,\overline d_i]$, where $\underline d_i<0<\overline d_i$. Suppose the Lyapunov conditions in Theorem~\ref{thm:lyap_ct_dt} hold on $\mathcal S_\rho$. If the following conditions are satisfied:
\vspace{-2pt}
\begin{equation}
\label{eq:boundary}
\text{CT:}\quad x_i \cdot f_{\pi,i}(x)<  0, \; \forall \, x\in \mathcal S_\rho\cap\partial\mathcal D,\;
\forall \, i\in I_\partial(x),\quad~~~~~~~~
\text{DT:}\quad g_\pi(x)\in\mathcal D, \; \forall\, x\in \mathcal S_\rho,
\vspace{-2pt}
\end{equation}
where $I_\partial(x)=\{i:x_i=\underline d_i\text{ or }x_i=\overline d_i\}$, then $\mathcal S_\rho$ is strongly forward invariant and every trajectory starting in $\mathcal S_\rho$ converges to the origin. Consequently, $\mathcal S_\rho\subseteq\mathcal R$. 
\end{proposition}

\paragraph{Extension to Hybrid Systems:}
The above discussion can be extended to systems with hybrid dynamics using the formalism of \cite{bookHDS}. In particular, we consider hybrid systems with state $\xi=(x,\zeta)\in\mathbb{R}^n\times\mathcal Z$, where $\mathcal Z$ is compact and $\zeta$ models auxiliary variables such as logic modes, timers, etc. In this case, the closed-loop hybrid dynamics are given by
\vspace{-1pt}
\begin{equation}
\label{eq:hybrid_dynamics}
\mathcal H_\pi:\quad
\begin{cases}
\dot{\xi}= f_\pi(\xi):=f(\xi,\pi(\xi)), & \xi\in C,\\
\xi^+= g_\pi(\xi):=g(\xi,\pi(\xi)), & \xi\in D,
\end{cases}
\vspace{-1pt}
\end{equation}
where $C,D$ are the flow and jump sets, and $f_\pi,g_\pi$ are called the flow and jump maps, respectively; see \citet[Ch. 1]{bookHDS}. We assume that $C$ and $D$ are closed, and that $f_\pi$ and $g_\pi$ are continuous. Note that when $D=\emptyset$, we recover the CT system \eqref{eq:dynamics}, and when $C=\emptyset$, we recover the DT system \eqref{eq:dynamics}. The following theorem, adapted from \citet[Ch. 3]{bookHDS}, shows sufficient Lyapunov-based conditions for asymptotic stability of the set $\mathcal A = \{0\} \times \mathcal Z$ for system \eqref{eq:hybrid_dynamics}.

\begin{theorem}\label{thm:lyap_hybrid}
Let $\mathcal D\subseteq\mathbb R^n \times \mathcal{Z}$ satisfy
$\mathcal A\subset\operatorname{int}\mathcal D$, and suppose that $g_{\pi}(\mathcal{A}\cap D)\subseteq \mathcal{A}$. Let $V:\mathcal D\to\mathbb R_{\geq 0}$ be continuous and positive
definite with respect to $\mathcal A$, and suppose that $V$ admits
a continuously differentiable extension to an open neighborhood of
$(C\cap\mathcal D)\setminus\mathcal A$, and that the following holds:
\vspace{-1pt}
\begin{align}
\label{eq:hybrid_lyap}
    \langle \nabla V(\xi),f_\pi(\xi)\rangle &< 0,
    \quad \forall \xi\in(C\cap\mathcal D)\setminus\mathcal A,\\
    V(g_\pi(\xi))-V(\xi) &< 0,
    \quad \forall \xi\in(D\cap\mathcal D)\setminus\mathcal A.
    \label{eq:hybrid_lyap_jump}
\vspace{-1pt}
\end{align}
Then, $\mathcal A$ is locally asymptotically stable. If all maximal solutions with range in a compact subset of $\mathcal D$ are complete, then the ROA of $\mathcal{A}$ contains every strongly forward-invariant compact set $K\subseteq\mathcal D$.
\end{theorem}

\begin{corollary}[{Persistent flowing, adapted from~\citet[Proposition~3.27]{bookHDS}}]
\label{corollary}
Suppose the assumptions of Theorem~\ref{thm:lyap_hybrid} hold, except that the jump condition~\eqref{eq:hybrid_lyap_jump} is relaxed to 
$V(g_\pi(\xi))-V(\xi)\leq0$
for all $\xi\in (D\cap\mathcal{D}) \setminus \mathcal A$. If every maximal solution starting sufficiently close to $\mathcal A$ is complete and flows for an infinite amount of time, then $\mathcal A$ is locally asymptotically stable.
\end{corollary}
\begin{proposition}[Proposition~\ref{prop:roa} for~\eqref{eq:hybrid_dynamics}, proof in Appendix~\ref{app:proof_roa_hybrid}]
\label{prop6}
Let $\mathcal B=\prod_{i=1}^n[\underline d_i,\overline d_i]$,
where $\underline d_i<0<\overline d_i$, and set
$\mathcal D=\mathcal B\times\mathcal Z$. Suppose the assumptions of Theorem~\ref{thm:lyap_hybrid} hold with inequalities~\eqref{eq:hybrid_lyap} and~\eqref{eq:hybrid_lyap_jump} valid on $(C\cap \mathcal S_\rho)\backslash\mathcal{A}$ and $(D\cap \mathcal S_\rho)\backslash\mathcal{A}$, respectively. If the following conditions are satisfied
\begin{equation*}
    x_i\cdot [f_{\pi,x}(\xi)]_i< 0,~ \forall\,\xi=(x,\zeta)\in C\cap \mathcal S_\rho,~
       \forall\,i\in I_\partial(x),~~~~\text{and}~~~~g_\pi(\xi)\in\mathcal D,~ \forall\,\xi\in D\cap \mathcal S_\rho,
\vspace{-4pt}
\end{equation*}
where $f_{\pi,x}$ is the $x$-component of $f_\pi$ and
$I_\partial(x)=\{i:x_i=\underline d_i
\text{ or }x_i=\overline d_i\}$, then every solution of \eqref{eq:hybrid_dynamics} starting in $\mathcal S_\rho$ remains in
$\mathcal S_\rho$ on its domain, and every complete solution starting
in $\mathcal S_\rho$ converges to $\mathcal A$. If every solution
starting in $\mathcal S_\rho$ is complete, then $\mathcal S_\rho\subseteq\mathcal R$.
\end{proposition}

\begin{figure}[h]
    \vspace{-16pt}
    \centering
    \includegraphics[width=0.95\textwidth]{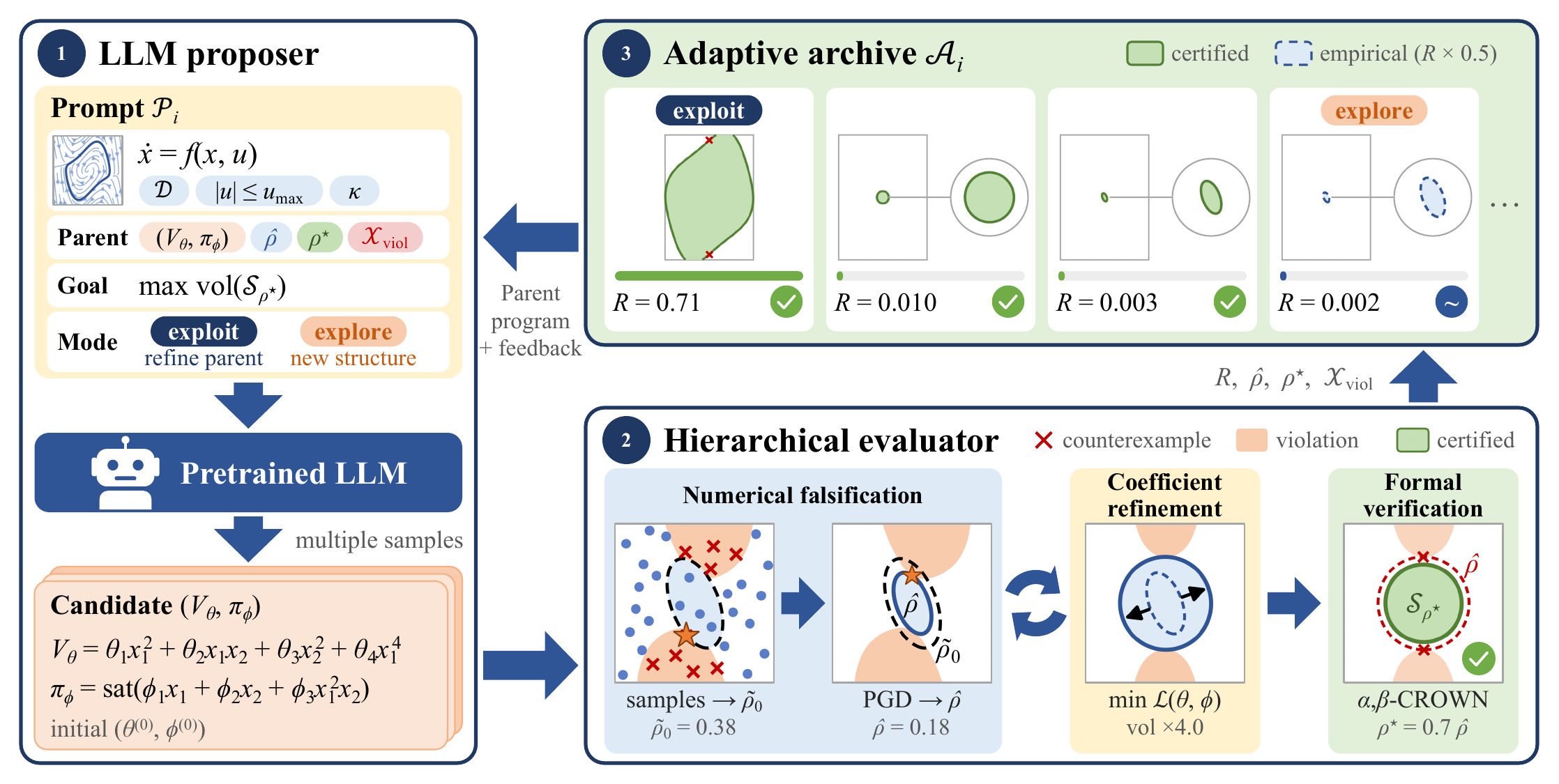}
    \tightcaption[2pt]
    \caption{\small \textbf{Overview of LyapEvolve.} At each iteration, system context and feedback from the adaptive archive are assembled into a structured prompt, guiding the LLM to propose better candidates. These generated candidates undergo numerical falsification, iterative coefficient refinement, and formal verification to estimate and certify their ROAs. Evaluation results and verification diagnostics then update the adaptive archive, from which promising parent programs are selected to guide subsequent exploration and exploitation, closing the recursive self-improvement loop.} 
    \label{fig:framework} 
    \vspace{-16pt}
\end{figure}

\section{Proposed Method}
This section introduces \emph{LyapEvolve}, an LLM-driven RSI framework for jointly synthesizing analytical Lyapunov functions and stabilizing controllers to maximize certified ROAs. Its search loop, shown in Figure~\ref{fig:framework}, has three components: (1) an LLM proposer generating certificate--controller pairs by reasoning over dynamics and verification feedback, (2) a hierarchical evaluator that detects stability violations, refines candidate coefficients, and formally certifies ROA inner approximations, and (3) an adaptive archive retaining high-performing candidates and their verification diagnostics, from which parent programs are sampled for subsequent iterations. The iterative synthesis–verification loop progressively refines certificates and controllers toward larger certified ROAs.

\subsection{LLM Proposer}
Although Lyapunov-based conditions (c.f. Theorems~\ref{thm:lyap_ct_dt} and~\ref{thm:lyap_hybrid}) provide explicit stability criteria, constructing analytical Lyapunov functions and stabilizing controllers that satisfy them often requires dynamics-specific insight and iterative trial and error. Such constructions may involve identifying nonlinear state couplings, energy-like terms, or suitable feedback laws. We therefore use pretrained LLMs, guided by feedback-based prompting, to propose diverse certificate--controller candidates.

\paragraph{Prompt Construction:}
At the $i$-th iteration, the LLM receives a structured prompt $\mathcal P_i$ containing a system context and an adaptive context. The \emph{system context} specifies the dynamics, the domain of interest $\mathcal D$, the control input constraints, and the objective of enlarging the certified ROA. It also states the Lyapunov conditions to be certified. For continuous-time systems, candidates must satisfy $L_{f_{\pi}}V(x)\leq -\kappa V(x)$, with analogous decrease conditions for discrete-time and hybrid systems, where the margin $\kappa>0$ makes verification more reliable. The \emph{adaptive context} conveys both the current state of the search and the direction of the next proposal. It lists the best programs found so far and provides one parent program selected from the adaptive archive, with its evaluation results and verification diagnostics (Section~\ref{subsec:adaptive_feedback}). The LLM is instructed to build on this parent in one of two modes: an \emph{exploitation} prompt asks it to refine the parent by repairing the reported violations, whereas an \emph{exploration} prompt asks for a new analytical structure that avoids the parent's failures. Mixing the two modes promotes improvement while reducing the risk of premature convergence.

For continuous-time and discrete-time systems, we initialize the search with quadratic Lyapunov functions derived from local linearization and linear quadratic regulator (LQR)-based controllers. For hybrid systems, we use local quadratic Lyapunov functions under state-dependent switching and a common quadratic Lyapunov function under arbitrary switching, and we start from scratch under time-dependent switching. Appendix~\ref{app:prompt} details the prompt with an example.

\paragraph{LLM Program Generation:} Conditioned on prompt $\mathcal P_i$, the LLM proposes a Lyapunov function $V_\theta$ and, when applicable, a feedback policy $\pi_\phi$, together with their coefficients $(\theta,\phi)$. For hybrid systems, the certificate structure follows the switching assumptions, while output-feedback policies use only available measurements or observer variables. Since numerical coefficients are difficult to tune through token generation alone, the LLM is responsible for the symbolic forms, and the hierarchical evaluator then refines their coefficients without changing the forms (Section~\ref{subsec:verification}).

\vspace{-4pt}
\subsection{Hierarchical Evaluator: Falsification, Refinement, and Verification}
\label{subsec:verification}
For a candidate $(V_\theta,\pi_\phi)$, we call $\rho$ the \emph{level} of $\mathcal S_\rho$ and call it \emph{admissible} if $\mathcal S_\rho$ satisfies the sufficient conditions in Proposition~\ref{prop:roa} (Proposition~\ref{prop6} for hybrid systems), so that $\mathcal S_\rho\subseteq\mathcal R$. Since $\mathcal S_\rho$ grows with $\rho$, we seek its largest admissible level $\rho_{\max}$. Instead of repeated formal verification, we develop a hierarchical evaluator that (1) detects violations through numerical falsification and estimates an empirical upper bound $\hat\rho\ge\rho_{\max}$, (2) refines the candidate coefficients to enlarge the estimated region $\mathcal S_{\hat\rho}$ with the analytical structure fixed, and (3) formally verifies the conditions at a level $\rho^\star\le\rho_{\max}$ to obtain a certified ROA inner approximation $\mathcal S_{\rho^\star}$.

\paragraph{Numerical Falsification:} 
Given $(V_\theta,\pi_\phi)$, we first check symbolic expression validity, equilibrium conditions, and local stability of the linearized closed-loop dynamics. Candidates failing these checks are rejected. For the remaining candidates, we estimate $\hat\rho$ in two stages, shown here for a DT system in \eqref{eq:dynamics} on the box $\mathcal D$ of Proposition~\ref{prop:roa}. The first stage draws random states $\mathcal X \subseteq \mathcal D$ and evaluates the violations of positivity, Lyapunov decrease, and forward invariance following:
\vspace{-3pt}
\begin{equation*}
h_{\mathrm{pos}}=\frac{-V_\theta}{\max\{V_\theta,\varepsilon\}},\quad
h_{\mathrm{dec}}=\frac{\Delta_{g_{\pi_\phi}}V_\theta+\kappa V_\theta}{\max\{V_\theta,\varepsilon\}},\quad
h_{\mathrm{inv}}=\max_{i} \; \max\{g_{\pi_\phi,i}-\overline d_i,\,\underline d_i-g_{\pi_\phi,i}\}.
\vspace{-3pt}
\end{equation*}
Their maximum $h = \max\{h_{\mathrm{pos}}, h_{\mathrm{dec}}, h_{\mathrm{inv}}\}$ is positive exactly at counterexamples, which form ${\mathcal X_{\mathrm{viol}}^{(0)}=\{x\in\mathcal X:h(x)>0\}}$. Any counterexample with $V_\theta(x)<0$ lies in every $\mathcal S_\rho$, so the candidate with negative function value is rejected. Otherwise, $\tilde\rho_0=\min_{x\in\mathcal X_{\mathrm{viol}}^{(0)}}V_\theta(x)$ is an initial upper bound on $\rho_{\max}$, or $\tilde\rho_0=\max_{x\in\mathcal D}V_\theta(x)$ if $\mathcal X_{\mathrm{viol}}^{(0)
} = \emptyset$. The second stage searches for further counterexamples in rounds $r = 0,1,\dots,N$. Each round $r$ solves a constrained optimization problem $\max_{x\in\mathcal S_{\tilde\rho_r}}\ \max\{h_{\mathrm{dec}}(x),\,h_{\mathrm{inv}}(x)\}$
by projected gradient descent (PGD) at the \emph{search level} $\tilde\rho_r$, starting from $\tilde\rho_0$ at round 0. Since a counterexample $\bar x$ rules out every level at or above $V_\theta(\bar x)$, the counterexamples $\mathcal X_{\mathrm{viol}}^{(r)}$ of round $r$ set the next search level $\tilde\rho_{r+1}= \min_{x\in\mathcal X_{\mathrm{viol}}^{(r)}}V_\theta(x)$. The search stops when PGD finds no counterexample below the current search level, or after round $N$. The final search level gives the empirical upper bound $\hat\rho\ge\rho_{\max}$.

\paragraph{Coefficient Refinement:} 
The coefficients proposed by the LLM are rarely well tuned, so $\hat\rho$ often falls well below the level that the same analytical structure could reach with better coefficients. We therefore refine $(\theta,\phi)$, with the structure fixed, to enlarge $\mathcal S_{\hat\rho}$. Since the conditions hold empirically on $\mathcal S_{\hat\rho}$, we minimize their violations over the expanded target set $\mathcal S_{\mathrm{target}}=\{x\in\mathcal D:V_\theta(x)\le\lambda\hat\rho\}$ with an expansion factor $\lambda>1$, using the Adam optimizer~\citep{kingma2014adam} on the loss $\mathcal L(\theta,\phi)=\mathbb E_{x\in\mathcal S_{\mathrm{target}}}\big[\operatorname{ReLU}(h_{\mathrm{pos}})+\operatorname{ReLU}(h_{\mathrm{dec}})+\operatorname{ReLU}(h_{\mathrm{inv}})\big]$. Numerical falsification then recomputes $\hat\rho$ for the refined coefficients. Alternating the two steps for several rounds progressively enlarges $\mathcal S_{\hat\rho}$, and the final candidate and its $\hat\rho$ are passed to formal verification.

\paragraph{Formal Verification:}
Since falsification and refinement check only sampled states, $\mathcal S_{\hat\rho}$ carries no guarantee. We therefore search downward from $\hat\rho$ for the largest level that GPU-accelerated \mbox{$\alpha,\beta$-CROWN}~\citep{xu2020automatic,wang2021betacrown} can formally verify, using at most $K$ calls. Call~$k$ takes a \emph{trial level} $\rho^{(k)}$ and either proves the conditions in Proposition~\ref{prop:roa} or~\ref{prop6} on $\mathcal S_{\rho^{(k)}}$, returns a counterexample $\bar x^{(k)}$, or reaches its time limit. Since PGD may miss violations, the first trial level lies slightly below the empirical bound, $\rho^{(1)}=\mu\hat\rho$ with $\mu\in(0,1)$. As in falsification, a counterexample rules out all levels $\rho\ge V_\theta(\bar x^{(k)})$, so after a failed call the trial level shrinks to $\rho^{(k+1)}=\gamma V_\theta(\bar x^{(k)})$, or to $\rho^{(k+1)}=\gamma\rho^{(k)}$ after a timeout, with a shrinkage factor $\gamma\in(0,1)$. The first proven trial level is the certified level $\rho^\star>0$, whose set $\mathcal S_{\rho^\star}$ is the certified ROA inner approximation used to rank the candidate. If no call succeeds, $\rho^\star=0$.

\subsection{Feedback-based Prompting: Verification-guided Adaptive Search}
\label{subsec:adaptive_feedback}
To recursively improve proposed candidates, LyapEvolve relies on an adaptive archive $\mathcal A_i$ that stores the best $M$ programs evaluated up to iteration $i$ with their verification diagnostics and feeds them back to the LLM through prompts for self-reflection. A reward decides which programs are kept and sampled as parents, while the diagnostics show the LLM what to repair and where to explore.

\paragraph{Reward-based Parent Selection:}
Each evaluated program $P=(V_\theta,\pi_\phi)$ receives the reward
\begin{equation*}
R(P)=\frac{\operatorname{vol}(\mathcal S_{\rho^\star})}{1+e(P)},\qquad
e(P)=\operatorname{ReLU}\Big(\frac{C_V}{\bar C_V}-1\Big)+\operatorname{ReLU}\Big(\frac{C_{\mathrm{dec}}}{\bar C_{\mathrm{dec}}}-1\Big),
\end{equation*}
where $C_V$ and $C_{\mathrm{dec}}$ are the complexities of the symbolic expressions of $V_\theta$ and of $L_{f_\pi}V_\theta$ or $\Delta_{g_\pi} V$. The penalty $e(P)$ grows only once they exceed the thresholds $\bar C_V$ and $\bar C_{\mathrm{dec}}$, keeping candidates verifiable. If no level is certified ($\rho^\star=0$), the reward is evaluated on $\mathcal S_{\hat\rho}$ and discounted by $0.5$ to prioritize certified programs. Parents are sampled with probabilities decreasing in rank, so the selection favors high-performing programs while maintaining exploration of lower-ranked ones.

\paragraph{Verification-guided Feedback:}
For each sampled parent, the prompt reports (i) the size of its certified and estimated regions, $\operatorname{vol}(\mathcal S_{\rho^\star})$ and $\operatorname{vol}(\mathcal S_{\hat\rho})$, (ii) the formal verification result if available, (iii) six \emph{limiting points}, the counterexamples with the smallest $V_\theta$, which show where the region stops growing, and (iv) six \emph{highest-violation points}, which show where the most severe violations occur. Each point lists its location $x$, the violated condition, and the violation magnitude. The prompt also includes the three best archive programs with their rewards and ideas. These diagnostics locate where and why the conditions fail, giving the LLM concrete evidence for its self-reflection.

\section{Experiments}
\label{sec:experiment}
We evaluate \emph{LyapEvolve} on 20 nonlinear systems including continuous-time, discrete-time, and hybrid systems of up to 8D, with dynamics given in Appendix~\ref{app:dynamics}. Section~\ref{subsec:quantitative} compares the certified ROA region, formal verification time, and success rate with baselines, and Section~\ref{subsec:qualitative} illustrates how the certified regions and certificate structures evolve during the search. We use \llmname{} as the LLM proposer in all experiments. Formal verification excludes the small box $\mathcal{H} = \{x : |x_i| < 10^{-3} d_i,\ i = 1, \dots, n\}$ around the origin, where $d_i$ is the half-width of $\mathcal{D}$ along the $i$-th axis, to avoid numerical issues. Each baseline is verified against the same conditions, with its own excluded region no smaller than $\mathcal H$, so the comparison does not favor LyapEvolve.

\paragraph{Baselines:} 
For continuous-time systems, we use the two-stage neural controller synthesis of \citet{li2025twostage}. For discrete-time systems, we use the neural Lyapunov synthesis methods of \citet{yang2024lyapunovstable} and \citet{shi2024ctbab}. For hybrid systems, we use sum-of-squares (SOS) optimization~\citep{papachristodoulou2005tutorial}, counterexample-guided Lyapunov synthesis with mixed-integer verification~\citep{chen2021learning}, and neural multiple Lyapunov functions for switched systems~\citep{huang2025stability}. Appendix~\ref{app:baseline} details the configurations of all six baselines.

\begin{table}[h]
\centering
\tightcaption[0pt][2pt]
\caption{\footnotesize Baseline comparison over 4 random seeds. \textbf{ROA}: mean size of the certified region $\mathcal S_{\rho^\star}$. \textbf{Time}: mean formal verification time (s). \textbf{Success}: percentage of seeds yielding a formally certified pair. $^\dagger$PGD falsification only, as formal verification is too costly. $^\star$SOS finds no valid certificate in any degree within 8 hours.}
\label{tab:three_part_comparison}
\footnotesize
\renewcommand{\arraystretch}{0.90}
\setlength{\tabcolsep}{2pt}
\begin{tabular*}{\linewidth}{@{\extracolsep{\fill}}lc ccc ccc@{}}
\toprule
\multicolumn{8}{c}{\textbf{(a) Continuous-time Systems}} \\
\cmidrule(lr){1-8}
 & & \multicolumn{2}{c}{\textbf{ROA} $\uparrow$} & \multicolumn{2}{c}{\textbf{Time (s)} $\downarrow$} & \multicolumn{2}{c}{\textbf{Success (\%)} $\uparrow$} \\
\cmidrule(lr){3-4} \cmidrule(lr){5-6} \cmidrule(lr){7-8}
\textbf{System} & \textbf{Baseline} & Base. & Ours & Base. & Ours & Base. & Ours \\
\midrule
Controlled Van der Pol (2D) & Li & 20.3 & \textbf{85.8} & 52.5 & \textbf{17.6} & 100 & \textbf{100} \\
Cart-pole (4D)$^\dagger$    & Li & 248 & \textbf{311} & -- & \textbf{56.3} & -- & \textbf{100} \\
Planar quadrotor (6D)$^\dagger$ & Li & $7.4\times10^{5}$ & $\mathbf{4.6\times10^{6}}$ & -- & \textbf{415} & -- & \textbf{100} \\
Ducted fan (6D)$^\dagger$   & Li & $2.87\times10^{3}$ & $\mathbf{1.4\times10^{4}}$ & -- & \textbf{107} & -- & \textbf{100} \\
\bottomrule
\end{tabular*}

\vspace{1pt}

\begin{tabular*}{\linewidth}{@{\extracolsep{\fill}}lc ccc ccc@{}}
\toprule
\multicolumn{8}{c}{\textbf{(b) Discrete-time Systems}} \\
\cmidrule(lr){1-8}
 & & \multicolumn{2}{c}{\textbf{ROA} $\uparrow$} & \multicolumn{2}{c}{\textbf{Time (s)} $\downarrow$} & \multicolumn{2}{c}{\textbf{Success (\%)} $\uparrow$} \\
\cmidrule(lr){3-4} \cmidrule(lr){5-6} \cmidrule(lr){7-8}
\textbf{System} & \textbf{Baseline} & Base. & Ours & Base. & Ours & Base. & Ours \\
\midrule
Path tracking (L, 2D) & Yang / Shi & 11.0 / 23.5 & \textbf{26.8} & 71 / 59 & \textbf{10.4} & 50 / 100 & \textbf{100} \\
Path tracking (S, 2D)  & Yang / Shi & 7.66 / 19.3 & \textbf{20.6} & 28 / 44 & \textbf{9.9}  & 25 / 100 & \textbf{100} \\
Cart-pole (4D)                        & Yang / Shi & 0.97 / 1.38 & \textbf{1.65} & 83 / 59 & \textbf{24.3} & 50 / 75  & \textbf{100} \\
Planar quadrotor (state, 6D)          & Yang / Shi & 6.38 / 69.8 & \textbf{85.8} & 3295 / 289 & \textbf{282} & 100 / 100 & \textbf{100} \\
Planar quadrotor (output, 8D)         & Yang / Shi & $6.4\times10^{-14}$ / $1.0\times10^{-6}$ & $\mathbf{2.4\times10^{-6}}$ & 14760 / 4819 & \textbf{470} & 75 / 50 & \textbf{100} \\
\bottomrule
\end{tabular*}

\vspace{1pt}

\begin{tabular*}{\linewidth}{@{\extracolsep{\fill}}lc ccc ccc@{}}
\toprule
\multicolumn{8}{c}{\textbf{(c) Hybrid Systems}} \\
\cmidrule(lr){1-8}
 & & \multicolumn{2}{c}{\textbf{ROA} $\uparrow$} & \multicolumn{2}{c}{\textbf{Time (s)} $\downarrow$} & \multicolumn{2}{c}{\textbf{Success (\%)} $\uparrow$} \\
\cmidrule(lr){3-4} \cmidrule(lr){5-6} \cmidrule(lr){7-8}
\textbf{System} & \textbf{Baseline} & Base. & Ours & Base. & Ours & Base. & Ours \\
\midrule
Pendulum with elastic wall (2D)         & SOS / Chen  & 0.393 / 0.138 & \textbf{0.675} & -- / 13.1 & \textbf{8.9} & -- / 100 & \textbf{100} \\
Two-mode state-dependent switching (2D) & SOS         & 0.339 & \textbf{5.50} & -- & \textbf{33.0} & -- & \textbf{100} \\
Three-mode state-dependent switching (2D) & SOS / Huang & 7.77 / 3.08 & \textbf{16.6} & -- / \textbf{1.6} & 20.4 & -- / 100 & \textbf{100} \\
\midrule
Switched linear pair, $T{=}2.2$\,s (2D)    & SOS & global & global & -- & 162 & -- & \textbf{100} \\
Switched linear pair, $T{=}5$\,s (2D)      & SOS & global & global & -- & 14.7 & -- & \textbf{100} \\
Scalar impulsive, finite escape (1D)       & SOS & 0.853 & \textbf{0.858} & -- & 7.2  & -- & \textbf{100} \\
Impulsively damped Duffing (2D)            & SOS & 1.78 & \textbf{2.25}  & -- & 41.4 & -- & \textbf{100} \\
Scalar impulsive, non-polynomial flow (1D) & SOS & 1.77 & \textbf{1.95}  & -- & 15.8 & -- & \textbf{100} \\
Impulsively damped pendulum (2D)           & SOS & \textbf{17.49} & 15.0  & -- & 149  & -- & \textbf{100} \\
\midrule
Two-mode arbitrary switching (2D)       & SOS        & 6.56 & \textbf{10.7} & -- & 16.9 & -- & \textbf{100} \\
Car on dry/icy road (lateral, 4D)       & SOS         & 3.88 & \textbf{4.17} & -- & 44.4 & -- & \textbf{100} \\
Car on dry/icy road (full, 7D)          & SOS            & --$^\star$ & $\mathbf{3.6\times10^{-3}}$ & -- & 47.4 & -- & \textbf{100} \\
\bottomrule
\end{tabular*}
\vspace{-0.5cm}
\end{table}

\subsection{Quantitative Baseline Comparison}
\label{subsec:quantitative}
Table~\ref{tab:three_part_comparison} summarizes the baseline comparisons. For continuous-time systems (Table~\ref{tab:three_part_comparison}a), LyapEvolve improves the certified ROA region over \citet{li2025twostage} by 314\% on average across four benchmarks and formally certifies all of them within 17.6--415 seconds. On the three high-dimensional benchmarks, our formally certified ROAs even exceed the baseline regions, which are only empirical estimates from PGD falsification. The baselines cannot be formally verified in practice, because the cost of verifying neural certificates grows quickly with the state dimension. Even a  4D cart-pole takes about 21 hours. For discrete-time systems (Table~\ref{tab:three_part_comparison}b), LyapEvolve improves the certified ROA region over the stronger baseline, \citet{shi2024ctbab}, by 41\% on average across five benchmarks, verifies faster on all of them, and succeeds in every run. Notably, on the challenging 8D LiDAR-based output-feedback quadrotor, LyapEvolve certifies a $2.4\times$ larger ROA with $10.3\times$ faster formal verification, taking 470 seconds compared with 4819 seconds for \citet{shi2024ctbab} and 14760 seconds for \citet{yang2024lyapunovstable}. For hybrid systems (Table~\ref{tab:three_part_comparison}c), our benchmarks cover state-dependent, time-dependent, and arbitrary switching. Compared with SOS optimization, which covers all these classes, LyapEvolve improves the certified ROA region by 200\% on average across the nine benchmarks. Compared with learning-based methods, each designed for a single hybrid class, LyapEvolve generalizes across all classes with one framework while certifying $4.9\times$ and $5.4\times$ larger ROAs than \citet{chen2021learning} on piecewise-affine dynamics and \citet{huang2025stability} on state-dependent switching. Most importantly, on the 7D vehicle tracking system with non-polynomial dynamics and arbitrary road-friction switching, where SOS finds no valid certificate within 8 hours under any degree, LyapEvolve discovers an analytical certificate--controller pair with a formally certified ROA, which is, to our knowledge, the first formally certified mode-independent stabilizing controller for this system. In Appendix~\ref{app:best-car-sim}, we further simulate and compare it with the empirically validated neural controller of \citet{pmlr-v211-meng23a} to show the convergence guaranteed by our certificate.

\vspace{-6pt}
\subsection{Qualitative Analysis}
\label{subsec:qualitative}
\begin{figure*}[h]
    \centering
    \vspace{-8pt}
    \includegraphics[width=0.85\textwidth]{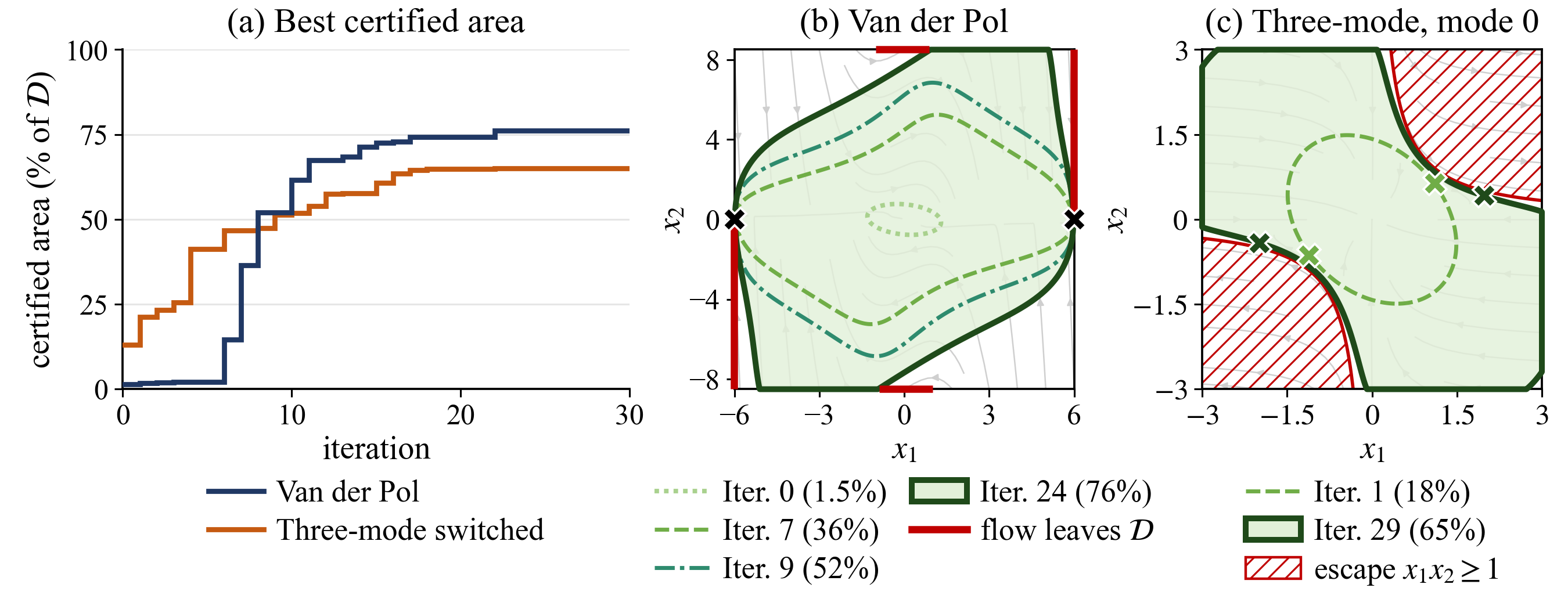}
    \tightcaption[0pt]
    \caption{\small Evolution of the LLM-generated certificates. (a) Best certified area found so far, in \% of $\mathcal D$. \mbox{(b)--(c)} Certified sets $\mathcal S_{\rho^\star}$ along the lineage of the final program. (b) Van der Pol at iterations 0, 7, 9, and 24. Red: segments of $\partial\mathcal D$ where the flow leaves $\mathcal D$. (c) Three-mode system, mode~0, at iterations 1 and 29. Hatched: escape region $x_1x_2\ge1$. Crosses: limiting points.}
    \label{fig:qualitative}
\vspace{-12pt}
\end{figure*}

Beyond the quantitative gains, we examine how LyapEvolve progressively discovers certificate structures that exploit the system dynamics. Figure~\ref{fig:qualitative}(a) tracks the best certified ROA area found up to each iteration of the best seed for the controlled Van der Pol oscillator and the three-mode state-dependent switched system. From quadratic initializations at 1.5\% and 13\% of $\mathcal D$, the LLM generates increasingly better certificates, enlarging the certified ROA to about 76\% and 65\%, respectively. We next analyze how, guided by verification feedback, the LLM identifies what limits each certified ROA and introduces nonlinear terms that reshape the certificate around it.

\paragraph{Controlled Van der Pol Oscillator:}
For this system, the obstacle to further enlargement is the domain boundary. Since $\dot x_1=x_2$ and the control acts only on $\dot x_2$, the flow points outward at ${x_1=\pm6}$ wherever $x_1x_2>0$ (red in \mbox{Figure~\ref{fig:qualitative}(b)}), and the forward-invariance condition of Proposition~\ref{prop:roa} forbids the certified set from touching these segments. By iteration~7, the set already reaches the boundary at $(\pm6,0)$, so its level $\rho$ cannot rise further. The LLM then adds $0.005x_1^6$, a term in $x_1$ alone that grows sharply as $|x_1|$ approaches 6 but stays small for small $|x_1|$. It therefore lifts $V$ at $(\pm6,0)$ far more than elsewhere, so $\rho$ can rise substantially. The larger $\rho$ admits larger $|x_2|$ for every $x_1\in(-6,6)$, stretching the set along $x_2$ and enlarging the ROA from 36\% to 52\% of $\mathcal{D}$.

\paragraph{Three-mode Switched System:}
Here, ROA enlargement is constrained by an escape region within $\mathcal D$. In mode 0, $\dot x_1=x_1(2x_1x_2-1)$ and $\dot x_2=-x_2$, so $p=x_1x_2$ satisfies $\dot p=2p(p-1)$. Trajectories with $p\ge1$ never converge. Those with $1/2<p<1$ converge only after a detour, as $|x_1|$ grows until $p$ falls to $1/2$. The closer $p$ starts to 1, the larger the detour, and near $p=1$ it leaves $\mathcal D$. A certified set must stay in $\mathcal D$, so it cannot reach $p=1$. The iteration 1 quadratic $V$ rises along the detour, which caps its level $\rho$ well before $p=1$. Because its sublevel sets are ellipses, this cap also cuts off the stable opposite-sign quadrants ($p<0$), certifying only 18\% of $\mathcal D$. A larger set thus needs a $V$ that decreases along the detour yet does not grow where $p<0$. By iteration 29, the LLM achieves both with a single term, $2.82\,p^2(1+\tanh(2p))$. For $0<p<1$, $p$ decreases along trajectories, so the term falls during the detour, offsetting the growth of $|x_1|$. For $p<0$, the $\tanh$ factor suppresses it, so the set also fills the opposite-sign quadrants, certifying 65\% of $\mathcal D$.

\vspace{-6pt}
\section{Conclusion}
This work presents \emph{LyapEvolve}, an LLM-driven RSI framework that jointly synthesizes analytical Lyapunov functions and stabilizing controllers to maximize certified ROAs. Its LLM proposer, hierarchical evaluator, and adaptive archive form a verification-guided loop that progressively enlarges the certified ROA. Across 20 continuous-time, discrete-time, and hybrid systems, LyapEvolve certifies larger ROAs than representative baselines with more efficient formal verification, including, to our knowledge, the first formally certified mode-independent controller for 7D vehicle tracking under arbitrary road-friction switching. Future work includes Lean-based theorem proving for verification beyond numerical bound propagation, and online test-time reinforcement learning that adapts the open-weight LLM for task-specific certificate discovery.

\subsection*{Generative AI Use}
In this work, we used generative AI tools to assist with coding and implementation of methods designed by the authors, and to polish parts of the manuscript for readability. AI-assisted implementations were checked and validated by the authors, and all AI-assisted writing was reviewed for accuracy against the underlying methods and results. The authors take full responsibility for the final content of the paper.

\acks{H. Zou and Y. Shi gratefully acknowledge support from the National Science Foundation via the grant ECCS 2442689, the Michael R. Anastasio LANL–UC Early Career Faculty Fellowship, DOE ASCR Award DE-SC0025495, the Schmidt Sciences AI2050 Early Career Fellowship, and an NVIDIA Academic Grant. J. I. Poveda acknowledges support from the National Science Foundation via the grant ECCS 2305756.}

\bibliography{l4dc2027-sample}

\newpage
\appendix
\paragraph{Computation Resources:} All experiments in this work were performed on a server with Nvidia RTX Pro 6000 Blackwell Server Edition 96 GB GPU.

\section{Proofs}
\label{app:proofs}

\subsection{Proof of Proposition~\ref{prop:roa}}
\label{proof~3}
\begin{proof}
For continuous-time systems, the boundary conditions~\eqref{eq:boundary} ensure that $f_\pi(x)$ points inward on every boundary of $\mathcal D$ intersecting $\mathcal S_\rho$, preventing trajectories from leaving through $\partial\mathcal D$. The Lyapunov decrease condition $L_{f_\pi}V(x)<0$ in Theorem~\ref{thm:lyap_ct_dt} prevents trajectories from crossing the level boundary $V(x)=\rho$ outward.

For discrete-time systems, given any $x_t\in\mathcal S_\rho$, the domain condition~\eqref{eq:boundary} and the Lyapunov decrease condition in Theorem~\ref{thm:lyap_ct_dt} give $g_\pi(x_t)\in\mathcal D$ and $V(g_\pi(x_t))\leq V(x_t)\leq\rho$, implying $x_{t+1}\in\mathcal S_\rho$ and establishing forward invariance by induction.

In both cases, $\mathcal S_\rho$ is forward invariant. Compactness of $\mathcal S_\rho$ and continuity of the dynamics ensure that maximal trajectories exist for all future time. Positive definiteness and strict Lyapunov decrease on $\mathcal S_\rho$ guarantee convergence to the origin, establishing $\mathcal S_\rho\subseteq\mathcal R$.
\end{proof}
\subsection{Proof of Proposition~\ref{prop6}}\label{app:proof_roa_hybrid}
\begin{proof}
For the hybrid system~\eqref{eq:hybrid_dynamics}, the boundary conditions ensure that the $x$-component of $f_\pi$ points inward on every boundary of $\mathcal B$ intersecting $C\cap\mathcal S_\rho$, preventing flows from leaving $\mathcal D$. The Lyapunov decrease condition~\eqref{eq:hybrid_lyap} prevents flows from crossing the level boundary $V(\xi)=\rho$ outward.

For jumps, given any $\xi\in(D\cap\mathcal S_\rho)\setminus\mathcal A$, the domain condition $g_\pi(\xi)\in\mathcal D$ and the Lyapunov decrease condition~\eqref{eq:hybrid_lyap_jump} imply $V(g_\pi(\xi))<V(\xi)\leq\rho$, ensuring $g_\pi(\xi)\in\mathcal S_\rho$. For $\xi\in D\cap\mathcal A$, the assumption $g_\pi(\mathcal A\cap D)\subseteq\mathcal A$ ensures the same conclusion. Both flows and jumps preserve $\mathcal S_\rho$, establishing strong forward invariance.

By positive definiteness and the strict Lyapunov decrease conditions~\eqref{eq:hybrid_lyap}--\eqref{eq:hybrid_lyap_jump}, together with compactness of $\mathcal S_\rho$, every complete solution starting in $\mathcal S_\rho$ converges to $\mathcal A$. If every solution starting in $\mathcal S_\rho$ is complete, then $\mathcal S_\rho\subseteq\mathcal R$.
\end{proof}

\newpage
\section{Testing Dynamics}
\label{app:dynamics}

In this section, we give the formulations of the test dynamics used in Section~\ref{sec:experiment}. The test dynamics fall into three classes: discrete-time systems, continuous-time systems, and hybrid systems. For the discrete-time systems, we write the dynamics in continuous time and obtain the discrete-time update with a fixed time step $\Delta t$, following \citet{yang2024lyapunovstable} and \citet{shi2024ctbab}. Every certificate must satisfy the Lyapunov conditions on its certified set $\mathcal{S}_\rho$, outside the box $H$ around the origin, with a decrease margin $\kappa$. For the continuous-time systems, the decrease condition is $\nabla V(x)^\top f(x, \pi(x)) \le -\kappa V(x)$ with $\kappa = 0.01$. For the discrete-time systems, it is $V(g(x, \pi(x))) - V(x) \le -\kappa V(x)$ with $\kappa = 0.001$ per step. For the hybrid systems, the decrease along the flows, or per step for the discrete-time hybrid systems, uses $\kappa = 0.01$, and every jump must satisfy $V_{q^+}(x^+) \le (1 - \kappa_J)\, V_q(x)$ with $\kappa_J = 0.01$. The time-dependent systems use $\kappa_J = 0$, because their decrease along the flow is already strict and the system has no discrete solutions.

\subsection{Discrete-time Systems}

The setups of the discrete-time systems used for testing follow \citet{yang2024lyapunovstable} and \citet{shi2024ctbab}. For the path tracking and the cart-pole, the update is an explicit Euler step, $x_{k+1} = x_k + \Delta_t\, f(x_k, u_k)$. For both planar quadrotors, the velocities are updated with an Euler step, and the positions with the midpoint rule, which uses the average of the old and the new velocity:
\[
\dot q_{k+1} = \dot q_k + \Delta t\, \ddot q(x_k, u_k), \qquad
q_{k+1} = q_k + \tfrac{\Delta t}{2}\,\big(\dot q_k + \dot q_{k+1}\big),
\]
where $q$ collects the positions and the pitch angle, and $\dot q$ their rates. For each discrete-time plant, we use the sampling period and integration scheme of the published model it is taken from, so that all methods certify the same map: $\Delta_t = 0.05$\,s with explicit Euler for path tracking and the cart-pole, and $\Delta_t = 0.01$\,s for both planar quadrotors, with explicit Euler for the velocities and the midpoint rule for the positions.

\paragraph{Path tracking:}
The path tracking dynamics models a car-like vehicle following a curved road at constant speed. It has two state variables. $d_e$, the cross-track error, measures how far the vehicle is from the path in meters, and $\theta_e$, the heading error, measures the angle between the direction the vehicle points and the direction of the path in radians. At speed $v$, wheelbase $L$, and path radius $R$, the path tracking is formulated as:
\begin{align*}
    \dot{d_e}= v \sin(\theta_e),~~~~~~\dot{\theta_e} = v \frac{s}{L}  -  \frac{\cos(\theta_e)}{R/v - \sin(\theta_e)},
\end{align*}
where $u$ is the steering deviation from its equilibrium value $L/R$, so the total steering is $ s = u + L/R$.  During the experiment, we set $v = 2 \: \mathrm{m/s}$, $L = 1 \: \mathrm{m}$, $R = 10 \: \mathrm{m}$, and $\mathcal{D} = \{(d_e, \theta_e) \mid |d_e| \leq 3, |\theta_e| \leq 3 \}$. We test two different constraint setups on steering magnitude: large steering setup $|s| \leq 0.84$ (L), and small steering setup $|s| \leq 0.5$ (S).

\paragraph{Cart-Pole:}
Cart-Pole models a cart of mass $m_c \: \mathrm{kg}$ sliding on a horizontal track and carrying a pole of mass $m_p \: \mathrm{kg}$ and length $l \: \mathrm{m}$  on a free hinge. The only input is a horizontal force on the cart. The task is to balance the pole upright and bring the cart back to the center of the track. One input controls two degrees of freedom, and the upright position is unstable without control. It has four state variables: ($p,\dot{p},\theta,\dot{\theta}$). The states $p, \dot{p}$ measure the position and velocity of the cart. The states $\theta, \dot{\theta}$ measure the pole angle from the upright direction in radians. The Cart-Pole is formulated as:
\begin{align*}
    \ddot{p} &= \frac{\Big(u + m_p \sin(\theta)\big( l \dot{\theta}^2 - g \cos(\theta)\big)\Big)}{m_c + m_p \sin^2(\theta)},\\
    \ddot{\theta} &= \frac{\big( -u  \cos(\theta) - m_p l \dot \theta^2 \cos(\theta) \sin(\theta) + (m_c + m_p) g  \sin(\theta)\big)}{l \big(m_c + m_p  \sin^2(\theta) \big)},
\end{align*}
where $g = 9.8$ is the gravitational acceleration. For the control input, we limit its magnitude as $|u| \leq 30\; \mathrm{N}$. We set $m_c = 1.0 \;\mathrm{kg}$, $m_p = 0.1\;\mathrm{kg}$, $l = 1.0\;\mathrm{m}$, and $\mathcal{D} = \{(p, \dot{p}, \theta, \dot{\theta}) \mid |p| \leq 1, |\dot{p}| \leq 1, |\theta| \leq 1, |\dot{\theta}| \leq 1 \}$.

\paragraph{Planar Quadrotor -- State Feedback:} The planar quadrotor models a rigid body with mass $m \: \mathrm{kg}$ moving in a vertical plane with a rotor at each end of its arm with length $l \: \mathrm{m}$. Each rotor pushes along the body's normal. The sum of the two thrusts lifts the vehicle. When the body is tilted the same sum also accelerates it sideways. The difference of the thrusts produces a torque that changes the tilt. So there are three degrees of freedom and two inputs, and sideways motion is only possible by tilting first. The task is to return to hover at the origin. It has six state variables. $x,y$ measure the 2D positions. $\theta$ measures the pitch of the rigid body. $\dot{x}, \dot{y}$ measure the velocity in two directions, and $\dot{\theta}$ measures rate of pitch changing. Denote the inertia as $I$ and $t_j = u_j + mg/2$ for $j = 1,2$, the 2D Quadrotor is formulated as:
\begin{align*}
    \ddot{x}= -\frac{\sin(\theta) (t_1 + t_2)}{m},~~~~
    \ddot{y}= \frac{\cos(\theta) (t_1 + t_2 )}{m} - g,~~~~
    \ddot{\theta}= \frac{l}{I} (t_1 - t_2).
\end{align*}
During the experiment, we set mass $m = 0.486 \: \mathrm{kg}$, arm length $l = 0.25\: \mathrm{m}$, and inertia $I = 0.00383 \: \mathrm{kg \cdot m^2}$. The control input is limited as $-2.38 \: \mathrm{N} \leq u_j \leq 3.58 \: \mathrm{N}$ so that $0 \leq t_j \leq  5.96 \: \mathrm{N}$. We test on $\mathcal{D} = \{(x, y, \theta, \dot{x}, \dot{y}, \dot{\theta}) \in \mathbb{R}^6 \mid |x|, |y| \leq 0.75, |\theta| \leq \pi/2, |\dot{x}|, |\dot{y}| \leq 4, |\dot{\theta}| \leq 3\}$. \newline

\paragraph{Planar Quadrotor -- Output Feedback:} We further consider the output-feedback setting of the planar quadrotor, where the controller has no direct access to the state and instead relies on a LiDAR sensor. The horizontal motion is dropped, and the objective is to hold the quadrotor at the height $y = 0$, which is $1\:\mathrm{m}$ above the ground. The plant state is $s = (y, \theta, \dot{y}, \dot{\theta}) \in \mathbb{R}^4$ with dynamics
\begin{align*}
  \ddot{y}= \frac{\cos\theta\,(t_1 + t_2)}{m} - g,~~~~~~~~
  \ddot{\theta}= \frac{l}{I}\,(t_1 - t_2),
\end{align*}
where $t_j = u_j + mg/2$, with the same physical parameters as in the state-feedback setting and the thrust limit $0 \le t_j \le 7.15\:\mathrm{N}$. The LiDAR measures the distance to the ground along four rays at the angles $\phi_i$, equally spaced in $[-0.149\pi, 0.149\pi]$, with a max range of $5\:\mathrm{m}$:
\begin{align*}
  z_i = h_i(s) = \min\left(\frac{y + 1}{\cos(\theta - \phi_i)},\ 5\right), \quad i = 1, \ldots, 4.
\end{align*}
Let $F$ denote the one-step update of the plant, obtained from the dynamics above as described at the beginning of this appendix, so that $s_{k+1} = F(s_k, u_k)$. An observer keeps an estimate $\hat{s}_k \in \mathbb{R}^4$ of the state. It compares the measurement with the one the estimate predicts, $\nu_k = z_k - h(\hat{s}_k)$. The controller applies $u_k = \pi(\hat{s}_k, \nu_k)$, and the estimate follows the model, corrected by this innovation,
\begin{align*}
  \hat{s}_{k+1} = F(\hat{s}_k, u_k) + \ell(\hat{s}_k, \nu_k),
\end{align*}
where $\ell$ is the observer correction. The controller and the observer correction are designed together. With the estimation error $e_k = s_k - \hat{s}_k$, the closed loop is an autonomous discrete-time system in the augmented state $\xi_k = (s_k, e_k) \in \mathbb{R}^8$, and the certificate is a function of $\xi$. We test on the domain of interest
\begin{align*}
  \mathcal{D} = \Big\{(s, e) \in \mathbb{R}^8 \mid\ & |y| \le 0.1,\ |\theta| \le 0.2\pi,\ |\dot{y}| \le 0.2,\ |\dot{\theta}| \le 0.2\pi, \\
  & |e_y| \le 0.05,\ |e_\theta| \le 0.1\pi,\ |e_{\dot{y}}| \le 0.1,\ |e_{\dot{\theta}}| \le 0.1\pi\Big\}.
\end{align*}
The objective is to stabilize the quadrotor at the hover height and drive the estimation error to zero at the same time.

\subsection{Continuous-time Systems}

The setups of the continuous-time systems used for testing follow~\citet{li2025twostage}. Specifically for the domain $\mathcal{D}$, we choose it as the largest domain they have reached at the end of the training. However, for angular position, we cap the absolute value to be smaller than $\pi$. Otherwise, the domain is repeated and larger certified volume does not provide any meaningful insight for real world application.

\paragraph{Van der Pol Oscillator:} The Van der Pol Oscillator is a nonconservative, oscillating system with nonlinear damping. The dynamics have two state variables, formulated as follows:
\begin{align*}
    \dot{x}_1= x_2,~~~~~ ~\dot{x}_2= -x_1 + \mu(1-x_1^2)x_2 + u,
\end{align*}
where $x_1$ represents the object’s position and $x_2$ is the object's velocity. Parameter $\mu \in \mathbb{R}^+$ indicates the strength of the damping. In the experiment, we set the domain $\mathcal{D} = \{(x_1, x_2) \in \mathbb{R}^2 \mid |x_1|\leq 6, |x_2|\leq 8.5 \}$ and $\mu = 1$. We choose the control input limit as $|u| \leq 1$. 

\paragraph{Cart-Pole:} The continuous-time Cart-Pole follows the same formulation as the discrete-time one. In the experiment, we set the domain of interest $\mathcal{D} = \{(p, \dot{p}, \theta, \dot{\theta}) \mid |p| \leq 3.6, |\dot{p}| \leq 12, |\theta| \leq 2.4, |\dot{\theta}| \leq 12\}$.

\paragraph{Planar Quadrotor -- State Feedback:} The continuous-time planar quadrotor follows the same formulation as the discrete-time one. In the experiment, we set the domain of interest as
\begin{equation*}
    \mathcal{D} = \{(x, y, \theta, \dot{x}, \dot{y}, \dot{\theta}) \in \mathbb{R}^6 \mid |x| \leq 12, |y| \leq 13.2, |\theta| \leq \pi, |\dot{x}| \leq 19.2, |\dot{y}| \leq 20.4, |\dot{\theta}| \leq 88.8\}.
\end{equation*} 
The control input is limited as $ 0 \leq t_j \leq 6\: \mathrm{N}$.

\paragraph{Ducted Fan:} The ducted fan models a rigid body moving in a vertical plane, controlled by two thrust inputs. One input generates a force along the body's horizontal axis and induces a rotational torque, while the other one provides thrust along the body's vertical axis. The translational dynamics are affected by the vehicle's orientation, gravity, and aerodynamic damping. The system has three degrees of freedom and six state variables $(x,y,\theta,\dot{x},\dot{y},\dot{\theta})$, where $x,y$ denote the horizontal and vertical positions, $\theta$ denotes the pitch angle, and $\dot{x},\dot{y},\dot{\theta}$ are their corresponding velocities. The objective is to stabilize the vehicle at the hovering equilibrium. Denote the two control inputs by $u_0,u_1$, the mass by $m$, the moment of inertia by $I$, the moment arm by $r$, the drag coefficient by $d$, and the gravitational acceleration by $g$. The ducted fan dynamics are formulated as
\begin{align*}
    \ddot{x}=
    \frac{-d\dot{x}+u_0\cos\theta-u_1\sin\theta}{m},~~~~
    \ddot{y}=
    \frac{-d\dot{y}+u_0\sin\theta+u_1\cos\theta}{m}-g,~~~~
    \ddot{\theta}= \frac{r}{I}u_0.
\end{align*}
During the experiment, we set $m=11.2 \: \mathrm{kg}$, $r=0.156 \: \mathrm{m}$, $I=0.0462 \: \mathrm{kg \cdot m^2}$, $d=0.1\: \mathrm{N\cdot s/m}$, and $g=0.28$. The control inputs are constrained by $|u_0| \leq 10$ and $0 \leq u_1 \leq 10$. The domain of interest is 
\begin{align*}
\mathcal{D}
=\big\{&(x,y,\theta,\dot{x},\dot{y},\dot{\theta})
\in\mathbb{R}^6 \mid |x|\leq 6, |y|\leq 7.2,
|\theta|\leq \pi, |\dot{x}|\leq 4.8,
|\dot{y}|\leq 3.6,
|\dot{\theta}|\leq 25.2
\big\}.
\end{align*}

\subsection{Hybrid Dynamical Systems}

We group the hybrid systems used in our experiments into three categories according to their switching and jump mechanisms.
The first category consists of state-dependent switching systems, including piecewise affine (PWA) systems and nonlinear switched systems whose dynamics change according to the current operating region.
The second category consists of time-dependent hybrid systems, where a timer triggers mode switches or state resets. The timer satisfies $\tau \in [0,T]$ with $\dot{\tau}=1$ during flows and is reset to zero at each jump. By incorporating the timer into the hybrid state, these systems can be represented as autonomous hybrid systems that flow while $\tau\in[0,T]$ and jump when $\tau=T$.
The third category consists of switched systems with prescribed or arbitrary switching, where mode transitions follow a specified switching rule or may occur arbitrarily.
For these hybrid systems, we search for Lyapunov functions that satisfy the decrease conditions in Theorem~\ref{thm:lyap_hybrid}, requiring strict decrease along both flows and jumps. Alternatively, for systems whose solutions flow for an infinite amount of time, we can apply Corollary~\ref{corollary}, which relaxes the jump condition to non-increase while maintaining strict decrease along flows.

\subsubsection{state-dependent switching systems}\label{B1}

\paragraph{Inverted Pendulum with an Elastic Wall:} An inverted pendulum balanced near the upright can lean against a soft wall placed slightly off the vertical. Once the pendulum reaches the wall, the wall pushes it back like a spring, so the dynamics change by region while the state never jumps. It is adapted from~\citet{chen2021learning}. The state is $x = (q, \dot{q})$, with $q$ the angle from the upright, and the input $u$ is the torque. With linearized gravity, the dynamics are
\begin{align*}
    \ddot{q} = \frac{g}{l}\,q + \frac{u}{m l^2} - \frac{k}{m l^2}\operatorname{relu}(q - d),
\end{align*}
where the last term is the wall force, active for $q \ge d$. We discretize with an explicit Euler step $\Delta t = 0.01\:\mathrm{s}$, which gives a PWA system with two modes, free and in contact. As in~\citet{chen2021learning}, we set $m = 1\:\mathrm{kg}$, $l = 1\:\mathrm{m}$, $g = 10\:\mathrm{m/s^2}$, $k = 100\:\mathrm{Nm/rad}$ and $d = 0.1\:\mathrm{rad}$, limit the torque to $|u| \le 4\:\mathrm{Nm}$, and test in $\mathcal{D} = \{(q, \dot{q}) \in \mathbb{R}^2 \mid |q| \le 0.2,\ |\dot{q}| \le 1.5\}$.

\paragraph{Two-mode Nonlinear Switched System:} A planar system that switches between two stable spirals according to the quadrant of the state, adapted from~\citet{9304201}, with an added cubic term that bounds the region of attraction. The state is $x = (x_1, x_2)$ and the system is autonomous:
\begin{align*}
    \text{mode 0 on } \{x_1 x_2 \ge 0\}: \quad \dot{x}_1 &= -0.1x_1 + x_2 + 0.5x_1^3, & \dot{x}_2 &= -10x_1 - 0.1x_2 + 0.5x_2^3, \\
    \text{mode 1 on } \{x_1 x_2 \le 0\}: \quad \dot{x}_1 &= -0.1x_1 + 10x_2 + 0.5x_1^3, & \dot{x}_2 &= -x_1 - 0.1x_2 + 0.5x_2^3.
\end{align*}
Mode 0 flows in the first and third quadrants and mode 1 in the second and fourth. Both flows turn clockwise and cross the coordinate axes transversally, so a switch is forced: $0 \to 1$ on the $x_1$-axis $\{x_2 = 0\}$ and $1 \to 0$ on the $x_2$-axis $\{x_1 = 0\}$, with the state unchanged. Both modes are stable spirals at the origin (eigenvalues $-0.1 \pm 3.16\,\mathrm{i}$), elongated in different directions. Because of the cubic term, either mode on its own diverges outside a small neighborhood of the origin, while the switched system converges from a much larger region, so a certificate has to exploit the switching. The domain of interest is $\mathcal{D} = \{(x_1, x_2) \mid |x_1|, |x_2| \le 3\}$. Since the mode is determined by the state, the ROA volume is estimated as the area of the set $\{x \in \mathbb{R}^2 \mid x_1 x_2 \ge 0,\ V_0(x) \le \rho^*\} \cup \{x \in \mathbb{R}^2 \mid x_1 x_2 \le 0,\ V_1(x) \le \rho^*\}$ for some $\rho^* \in \mathbb{R}_+$.

\paragraph{Three-mode Nonlinear Switched System.}
An abstract switched system with three nonlinear modes, adapted from~\citet{huang2025stability}, in which the state may switch to the next mode while it is inside a switching box. The state is $x = (x_1, x_2)$, the system is autonomous, and every mode flows on the whole domain:
\begin{align*}
    \text{mode 0}: \quad \dot{x}_1 &= -x_1 + 2x_1^2x_2, & \dot{x}_2 &= -x_2, \\
    \text{mode 1}: \quad \dot{x}_1 &= -x_1, & \dot{x}_2 &= -2x_2 + 0.1 x_1 x_2^2, \\
    \text{mode 2}: \quad \dot{x}_1 &= -3x_1 - 0.1 x_1 x_2^3, & \dot{x}_2 &= -x_2.
\end{align*}
A switch leaves the state unchanged and is allowed, but not forced, inside the switching boxes: $0 \to 1$ on $J_{01} = [-0.5, 0.5] \times [1.5, 2.5]$, $1 \to 2$ on $J_{12} = [1.5, 2.5] \times [-0.5, 0.5]$, and $2 \to 0$ on $J_{20} = [-0.5, 0.5] \times [-2.5, -1.5]$. Each mode is locally exponentially stable at the origin, but mode 0 has a finite escape time where $x_1 x_2 \ge 1$, so not every initial state converges and the region of attraction is bounded. We report the certified region for solutions that start in mode 0, with the domain of interest $\mathcal{D} = \{(x_1, x_2) \mid |x_1|, |x_2| \le 3\}$, so the ROA volume is estimated as the area of the set $\{x \in \mathbb{R}^2 \mid V_0(x) \leq \rho^*\} \cap \mathcal{D}$ for some $\rho^* \in \mathbb{R}_+$.

\subsubsection{Timer-triggered Systems}\label{B2}

\paragraph{Periodically Switched Linear Pair.}
A classical example, adapted from \citet{liberzon_switched_systems}, in which two stable linear systems alternate on a fixed schedule and the switched system can still be unstable. The state is $\xi=(x,q,\tau)\in\mathbb{R}^2\times\{1,2\}\times[0,T]$, where $x=(x_1,x_2)$, $q$ denotes the switching mode, and $\tau$ is the time since the last switch. Each mode is held for $T$ seconds, and the state is unchanged at a switch:
\[
\begin{aligned}
&\text{flow } (\tau \in [0, T]): && \dot x = A_q x, && \dot\tau = 1,\\
&\text{jump } (\tau = T): && x^+ = x, && \tau^+ = 0, \qquad q^+ = 3 - q,
\end{aligned}
\]
with
\[
A_1 = \begin{bmatrix} -0.1 & -1 \\ 2 & -0.1 \end{bmatrix}, \qquad
A_2 = \begin{bmatrix} -0.1 & -2 \\ 1 & -0.1 \end{bmatrix}.
\]
We test the periods $T = 2.2$\,s and $T = 5$\,s. Since the flows are linear, we seek a certificate that is valid on all of $\mathbb{R}^2$.

\paragraph{Scalar Impulsive System with Finite Escape.}
A scalar state that grows without bound and escapes in finite time, unless periodic impulses scale it down. The state is $\xi=(x,\tau)\in\mathbb{R}\times[0,T]$, where $\tau$ is the time since the last impulse:
\[
\begin{aligned}
&\text{flow } (\tau \in [0, T]): && \dot x = x + x^3, && \dot\tau = 1,\\
&\text{jump } (\tau = T): && x^+ = \gamma\, x, && \tau^+ = 0,
\end{aligned}
\]
with $T = 0.5$\,s and $\gamma = 0.5$. The domain of interest is $\mathcal{D} = \{x \in \mathbb{R} \mid |x| \le 1\}$.

\paragraph{Impulsively Damped Duffing Oscillator.}
A Duffing oscillator models a mass on a nonlinear spring. Here the spring softens with the deflection and there is no friction, so between impulses the oscillator conserves its energy. Its only dissipation comes from periodic impulses that halve the velocity. The state is $\xi=(x,\tau)\in\mathbb{R}^2\times[0,T]$, where $x=(x_1,x_2)$, with $x_1$ the position and $x_2$ the velocity, and $\tau$ is the time since the last impulse:
\[
\begin{aligned}
&\text{flow } (\tau \in [0, T]): && \dot x_1 = x_2, && \dot x_2 = -x_1 + x_1^3, && \dot\tau = 1,\\
&\text{jump } (\tau = T): && x_1^+ = x_1, && x_2^+ = 0.5\, x_2, && \tau^+ = 0,
\end{aligned}
\]
with $T = 1$\,s. The domain of interest is $\mathcal{D} = \{(x_1, x_2) \in \mathbb{R}^2 \mid |x_1|, |x_2| \le 1.5\}$.

\paragraph{Scalar Impulsive System with Non-polynomial Flow.}
The non-polynomial counterpart of the scalar impulsive system above. Its flow has the same linearization, $\dot x = x$, and also escapes in finite time. The state is $\xi=(x,\tau)\in\mathbb{R}\times[0,T]$, where $\tau$ is the time since the last impulse:
\[
\begin{aligned}
&\text{flow } (\tau \in [0, T]): && \dot x = \sinh(x), && \dot\tau = 1,\\
&\text{jump } (\tau = T): && x^+ = \gamma\, x, && \tau^+ = 0,
\end{aligned}
\]
with $T = 0.5$\,s and $\gamma = 0.5$. The domain of interest is $\mathcal{D} = \{x \in \mathbb{R} \mid |x| \le 2.5\}$.

\paragraph{Impulsively Damped Pendulum.}
An undamped pendulum whose only dissipation comes from periodic impulses that halve its angular velocity. It is the non-polynomial counterpart of the Duffing oscillator. The state is $\xi=(x,\tau)\in\mathbb{R}^2\times[0,T]$, where $x=(\theta,\omega)$, with $\theta$ the angle from the downward position and $\omega$ the angular velocity, and $\tau$ is the time since the last impulse:
\[
\begin{aligned}
&\text{flow } (\tau \in [0, T]): && \dot\theta = \omega, && \dot\omega = -\sin\theta, && \dot\tau = 1,\\
&\text{jump } (\tau = T): && \theta^+ = \theta, && \omega^+ = 0.5\, \omega, && \tau^+ = 0,
\end{aligned}
\]
with $T = 1$\,s. The domain of interest is $\mathcal{D} = \{(\theta, \omega) \in \mathbb{R}^2 \mid |\theta| \le \pi,\ |\omega| \le 3\}$.

\subsubsection{Arbitrarily Switched Systems}\label{B3}

\paragraph{Switched System under Alternating Switching.}
A discrete-time switched system, adapted from~\citet{debauche2024stability},
that alternates between two maps at each step.
The state is $\xi=(x,q)\in\mathbb{R}^2\times\{1,2\}$,
where $q$ denotes the switching mode.
There is no control input.
Each map consists of a mode-dependent linear part and a common cubic term:
\begin{align*}
  x^{+} &= 0.1\, A_q\, x + 0.05
  \begin{bmatrix}
    x_1^{3} \\ x_2^{3}
  \end{bmatrix},
  \qquad q^+=3-q,\\
  A_1 &= \begin{bmatrix}
    1.5519 & 0.4474 \\
    7.6412 & 7.4716
  \end{bmatrix},
  \qquad
  A_2 = \begin{bmatrix}
    0.4750 & 9.1755 \\
    1.8955 & 0.1850
  \end{bmatrix}.
\end{align*}
The domain of interest is
$\mathcal{D}=\{(x_1, x_2)\in\mathbb{R}^2
\mid |x_1|,|x_2|\le 2\}$.

\paragraph{Car Tracking Control under Arbitrary Switching.}
The car tracking problem considers a vehicle following a straight reference trajectory at a constant speed while the road condition switches between dry asphalt and ice. The system is adapted from~\citet{pmlr-v211-meng23a} and uses the nonlinear single-track vehicle model. Different road conditions give different tire-road friction coefficients, which affect the lateral and yaw dynamics. We consider two modes, $q \in \{1, 2\}$, for dry asphalt and ice. The friction coefficient $\mu_q$ switches arbitrarily between them and is unknown to the controller. The objective is to stabilize the tracking errors at the origin under arbitrary switching.

\textbf{Lateral Model (4D).}
We first consider a lateral tracking model in which the vehicle travels at the constant speed $v = v_{\mathrm{ref}}$. The state is $\xi=(x,q)\in\mathbb{R}^4\times\{1,2\}$, where $x=(y_e,\psi_e,r,\beta)$, with $y_e$ the lateral position error relative to the reference, $\psi_e$ the heading error, $r$ the yaw rate and $\beta$ the sideslip angle. The steering angle $\delta$ is the control input. Denote the vehicle mass by $m$, the yaw moment of inertia by $I_z$, the distances of the front and rear axles from the center of gravity by $l_f$ and $l_r$, and the wheelbase by $l_{\mathrm{wb}} = l_f + l_r$. The dynamics are
\begin{align*}
    \dot{y}_e &= v\sin(\psi_e + \beta), \\
    \dot{\psi}_e &= r, \\
    \dot{r} &= \frac{\mu_q m g C_S l_f l_r}{I_z l_{\mathrm{wb}}} \left(\delta - \frac{l_{\mathrm{wb}}}{v}\, r\right), \\
    \dot{\beta} &= \frac{\mu_q g C_S}{v} \left(\frac{l_r}{l_{\mathrm{wb}}}\,\delta - \beta\right) - r,
\end{align*}
where $C_S$ is the normalized tire cornering stiffness and $g$ the gravitational acceleration. The steering angle is limited to $|\delta| \le 1.066\,\mathrm{rad}$, and the domain of interest is
\begin{equation*}
    \mathcal{D}_4 = \{(y_e, \psi_e, r, \beta) \in \mathbb{R}^4 \mid |y_e|, |\psi_e|, |r|, |\beta| \le 1.5\}.
\end{equation*}

\textbf{Full Model (7D).}
We further consider the full nonlinear single-track model, which adds longitudinal motion, steering dynamics and acceleration-dependent load transfer. The state is $\xi=(x,q)\in\mathbb{R}^7\times\{1,2\}$, where $x=(x_e,y_e,\delta,v_e,\psi_e,r,\beta)$, with $x_e, y_e$ the longitudinal and lateral position errors, $\delta$ is the front-wheel steering angle, $v_e = v - v_{\mathrm{ref}}$ is the longitudinal velocity error, and $\psi_e, r, \beta$ are as in the lateral model. The two control inputs are the steering rate $\omega_\delta$ and the longitudinal acceleration $a$. Denote the height of the center of gravity by $h$, and define
\[
    \Lambda_f = g l_r - a h, \qquad \Lambda_r = g l_f + a h.
\]
The dynamics are
\begin{align*}
    \dot{x}_e &= v\cos(\psi_e + \beta) - v_{\mathrm{ref}}, \\
    \dot{y}_e &= v\sin(\psi_e + \beta), \\
    \dot{\delta} &= \omega_\delta, \\
    \dot{v}_e &= a, \\
    \dot{\psi}_e &= r, \\
    \dot{r} &= \frac{\mu_q m C_S}{I_z l_{\mathrm{wb}}} \Bigg[ l_f \Lambda_f \delta + (l_r \Lambda_r - l_f \Lambda_f)\beta - \frac{l_f^2 \Lambda_f + l_r^2 \Lambda_r}{v}\, r \Bigg], \\
    \dot{\beta} &= \frac{\mu_q C_S}{v\, l_{\mathrm{wb}}} \Bigg[ \Lambda_f \delta - (\Lambda_f + \Lambda_r)\beta + \frac{l_r \Lambda_r - l_f \Lambda_f}{v}\, r \Bigg] - r,
\end{align*}
where $v = v_{\mathrm{ref}} + v_e$. As in the environment of~\citet{pmlr-v211-meng23a}, both inputs are clipped at $|\omega_\delta| \le 12\,\mathrm{rad/s}$ and $|a| \le 12\,\mathrm{m/s^2}$. The domain of interest is
$\mathcal{D}_7 = \{(x_e, y_e, \delta, v_e, \psi_e, r, \beta) \in \mathbb{R}^7 \mid |x_e|, |y_e|, |\delta|, |v_e|, |\psi_e|, |r|, |\beta| \le 1.5\}.$

For both models we use the vehicle parameters
\[
\begin{gathered}
m = 1093.3\,\mathrm{kg}, \quad I_z = 1791.7\,\mathrm{kg\,m^2}, \\
l_f = 1.156\,\mathrm{m}, \quad l_r = 1.423\,\mathrm{m}, \\
h = 0.614\,\mathrm{m}, \quad C_S = 20.9, \quad g = 9.81\,\mathrm{m/s^2}.
\end{gathered}
\]
The reference speed is $v_{\mathrm{ref}} = 10\,\mathrm{m/s}$, and the friction coefficients are $\mu_1 = 1.0489$ for dry asphalt and $\mu_2 = 0.10489$ for ice.

\newpage

\section{Baseline Descriptions}
\label{app:baseline}

\subsection{Baselines for Discrete-time Systems}

\paragraph{\citet{yang2024lyapunovstable}.}
This paper introduced the formulation in which the Lyapunov conditions are required only on a verifiable sublevel set inside the region of interest. Later works, such as \citet{shi2024ctbab}, \citet{li2025twostage}, and ours, build on this line of work. Instead of requiring the Lyapunov conditions on the entire region of interest $\mathcal{D}$, the conditions are enforced only on a sublevel set $\mathcal{S}_\rho = \{x \in \mathcal{D} : V(x) \le \rho\}$, which is a certified inner approximation of the ROA. Learning then amounts to enlarging $\mathcal{S}_\rho$ while keeping it verifiable. The controller is a ReLU network whose output is clipped to the input limits, and the Lyapunov function is either a neural network $V(x) = |\phi(x) - \phi(0)| + \|(\epsilon I + R^\top R) x\|_1$ or a quadratic candidate $V(x) = x^\top(\epsilon I + R^\top R)x$. Training relies on adversarial attacks only and never calls a verifier. The region of interest grows over a curriculum of boxes $\mathcal{D}_1 \subset \mathcal{D}_2 \subset \cdots \subset \mathcal{D}$, and the same networks are trained throughout. In every iteration, projected gradient descent (PGD) first approximates the minimum of $V$ on the boundary of the current box $\mathcal{D}_k$, and the level is set to $\rho = m \cdot \min_{x \in \partial \mathcal{D}_k} V(x)$ with a scaling factor $m > 1$. The released configurations use $m = 2$ for the planar quadrotor. For path tracking, they use $m = 2$ in the first six stages and $m = 1.5$ in the last four. PGD then searches the current box for states that violate the decrease or the invariance condition, and these counterexamples are kept in a buffer on which the loss is minimized. A regularizer
\begin{equation*}
    \frac{w}{|\mathcal{X}_c|} \sum_{x_c \in \mathcal{X}_c} \max\Big(\frac{V(x_c)}{\rho} - 1, 0\Big)
\end{equation*}
pulls a set $\mathcal{X}_c \subseteq \mathcal{D}_k$ of candidate states, rebuilt at each stage, into $\mathcal{S}_\rho$ to enlarge the ROA. Each term vanishes for candidates already inside. Each stage runs a fixed number of iterations. After the last stage, a final PGD check is run, and the saved model is verified formally with $\alpha,\beta$-CROWN. The certified level is then found by bisection on $\rho$, starting from the value reached in training. We use their published code and configurations. For path tracking, we use the neural Lyapunov function of their paper, with hidden widths $16, 16, 8$, $R$ with 3 rows, and $\epsilon = 0.01$, together with a ReLU controller with three hidden layers of width $8$, trained over ten box stages. For the planar quadrotor, we run their example with a quadratic $V$, a ReLU controller with one hidden layer of width $8$, eight box stages up to $0.8$ of the region of interest, and $\kappa = 0.01$. Their paper reports the cart-pole only in a verification-time comparison on models trained by another method \citep{wu2023neural}, and it does not train a cart-pole controller. We therefore take the plant and the model architecture from \citet{shi2024ctbab}, which are a ReLU controller with one hidden layer of width $8$ and $|u| \le 30$, and a quadratic $V$ with $R \in \mathbb{R}^{6 \times 4}$. We set $\epsilon = 0.01$. All reported results are checked under the same Lyapunov conditions as ours by $\alpha,\beta$-CROWN.

\paragraph{\citet{shi2024ctbab}.}
CT-BaB keeps the formulation of \citet{yang2024lyapunovstable}, with the level fixed at $\rho = 1$, but replaces attack-only training with certified training. The region of interest is divided into small boxes that form the training set. In every training step, CT-BaB bounds the worst violation of the decrease and invariance conditions over each box with a fast verifier (CROWN) and minimizes these bounds, together with the violations found by PGD and a regularizer that enlarges $\{V \le 1\}$. Boxes on which the bound still allows a violation are split in two (training-time branch-and-bound), so the partition is refined where verification is hard, while boxes whose bound shows no violation are already verified during training. After training, the boxes that remain unverified are checked with $\alpha,\beta$-CROWN, and the model is verified once every box passes. In the experiments, we use their released code and configurations, taking the first checkpoint that passes their complete verification or the last one if none does for final formal verification. For path tracking, a neural network Lyapunov function $V(x) = |\phi(x) - \phi(0)| + \|(\epsilon I + R^\top R)\,x\|_1$ is trained together with a ReLU controller. For the cart-pole and the planar quadrotor with state feedback, the Lyapunov functions are represented as quadratic Lyapunov functions $V(x) = x^\top P x$ where $P = \epsilon I + R^\top R$ is a symmetric positive definite matrix, with ReLU controllers. For the planar quadrotor with output feedback, the quadrotor (height, pitch and their rates) is observed only through LiDAR measurements: a learned neural observer estimates the state, the controller acts on this estimate, and a quadratic Lyapunov function is learned on the eight-dimensional closed-loop state formed by the true state and the estimation error. All reported results are checked under the same Lyapunov conditions as ours by $\alpha,\beta$-CROWN.

\subsection{Baselines for Continuous-time Systems}

\paragraph{\citet{li2025twostage}.}
This work extends certified ROA enlargement to continuous-time systems with a two-stage training scheme. The Lyapunov function is a neural network with a sigmoid output, trained to approximate Zubov's function, which tends to $0$ at the origin and to $1$ at the boundary of the true ROA. In the first stage (ROA estimation), the controller and $V$ are trained jointly on states whose labels come from simulated closed-loop trajectories, and the training domain is enlarged iteratively as the estimated ROA approaches its boundary. In the second stage, the networks are refined in a counterexample-guided loop. The final model is verified with $\alpha,\beta$-CROWN, which they extend to bound the Lie derivative through the system Jacobian. Instead of a bisection over levels, they verify a single band $\{c_1 \le V \le c_2\}$ of the sublevel set, with $c_1$ slightly above $V(0)$ and $c_2$ close to $1$, on which $\dot V < 0$ must hold, so that $\{V \le c_2\}$ is invariant and every trajectory starting in it enters $\{V < c_1\}$. Whenever their verifier finds a violation in the band, it raises $c_1$ to the largest value of $V$ among the sampled violations plus $10^{-5}$, so that these states fall into $\{V < c_1\}$. For the comparison, we take their released checkpoints directly and evaluate them under our Lyapunov conditions on our region of interest $\mathcal{D}$, which is their final training domain with angle coordinates capped at $|\theta| \le \pi$ (beyond $\pi$ the states repeat and add no actual region of attraction). Their models cannot satisfy our conditions near the origin as they stand: the sigmoid output gives $V(0) > 0$ and a nonzero gradient at the origin, so $V$ is neither positive definite nor decreasing in a small neighborhood of it, and with our excluded box every released checkpoint certifies nothing. We therefore shift the function to $V - V(0)$, which has the same level sets and the same Lie derivative, and replace our excluded box by their own excluded set $\{V < c_1\}$. All other Lyapunov conditions are the same as ours. For the Van der Pol oscillator, the largest certified level is verified formally with $\alpha,\beta$-CROWN, starting from their own certified level. For the cart-pole, planar quadrotor, and the ducted fan, a formal check of their four-dimensional and six-dimensional models is out of reach (their own proof for the quadrotor covers only a band at level $0.2$ and takes 29 hours, and a formal verification call on 4-D cart-pole takes about 21 hours), so the level is estimated by PGD and is only an empirical upper bound.

\subsection{Baselines for Hybrid systems}

\paragraph{Sum-of-Squares (SOS) Methods.}
SOS methods cast the construction of a Lyapunov function as a semidefinite program (SDP). The Lyapunov function is a polynomial with unknown coefficients, and each Lyapunov condition requires some polynomial to be a sum of squares, which is a convex constraint on the coefficients. Since no learning-based method certifies all the hybrid classes in our benchmark, SOS serves as the classical baseline. For a direct comparison, we impose on SOS the conditions that our verifier checks, so that an SOS certificate is itself a certified result, and we measure its region with our volume estimator. SOS is deterministic, so we solve each degree $2d \in \{2, 4, 6, 8\}$ once and report the best one. Each degree is given a budget of 8 hours. 

\begin{definition}[SOS polynomial]
A polynomial $p(x)$ of degree $2d$ is a sum of squares, written $p \in \Sigma[x]$, if $p = \sum_{i} f_i^2$ for some polynomials $f_i$. Equivalently, $p(x) = z(x)^\top Q\, z(x)$ for some Gram matrix $Q \succeq 0$, where $z(x)$ collects all monomials of degree at most $d$. Matching coefficients gives linear equalities between $p$ and $Q$, so $p \in \Sigma[x]$ is a linear matrix inequality.
\end{definition}

\textbf{Certificate and Conditions.} We consider modes $q$ with polynomial flows $\dot x = f_q(x)$ on flow sets $C_q = \{x : g_{q,i}(x) \ge 0\}$ and polynomial jumps $x^+ = G(x)$ from $q$ to $q'$ on jump sets $J = \{x : b_i(x) \ge 0\}$, inside $\mathcal{D} = \{x : d_j^2 - x_j^2 \ge 0\}$. A discrete-time system is the special case in which every step is a jump. The candidate $V_q$ contains every monomial of degree $2$ to $2d$ and no constant or linear term, so that $V_q(0) = 0$ and $\nabla V_q(0) = 0$. Systems with state-dependent switching use one polynomial per mode, and systems with arbitrary switching use one common polynomial. For a level $\rho$ shared by all modes and $\mathcal{S}_q = \{x \in \mathcal{D} : V_q(x) \le \rho\}$, we impose
\begin{align*}
  V_q(x) &\ge \epsilon \|x\|^2, && \forall x, \\
  \nabla V_q(x)^\top f_q(x) &\le -\kappa V_q(x), && \forall x \in C_q \cap \mathcal{S}_q, \\
  \sigma\, f_{q,k}(x) &< 0, && \forall x \in C_q \cap \mathcal{S}_q,\ x_k = \sigma d_k,\ \sigma = \pm 1, \\
  V_{q'}(G(x)) &\le (1 - \kappa_J) V_q(x),\ \ G(x) \in \mathcal{D} \cap C_{q'}, && \forall x \in J \cap \mathcal{S}_q,
\end{align*}
with $\epsilon = 10^{-4}$, our margins $\kappa$ and $\kappa_J$, and a small tolerance that makes the strict inequality numerically strict. The third line is our inward-flow condition on the faces of $\mathcal{D}$. The fourth asks that a jump decrease $V$ and land in $\mathcal{D}$ and in the flow set of the next mode. Positivity is required for every $x$, including the box $H$ around the origin that our verifier excludes, so it is slightly stricter than ours. Since an SOS constraint asserts nonnegativity on all of $\mathbb{R}^n$, the local conditions are imposed through the S-procedure. To prove $p \ge 0$ on $\{x : h_1(x) \ge 0, \ldots, h_m(x) \ge 0\}$, it suffices to find multipliers $s_i \in \Sigma[x]$ with $p - \sum_i s_i h_i \in \Sigma[x]$, because every subtracted term is nonnegative on the set. There is one multiplier for each inequality that describes the set, namely the level $\rho - V_q \ge 0$, the flow or jump set, the box, and, for the faces, the face itself. Their degrees make every SOS condition of even degree at least $\deg V_q + 2$.

\textbf{Alternation.} The product of the multiplier of $\rho - V_q$ with $V_q$ makes the program bilinear, so we alternate between two SDPs \citep{topcu2008local}. Each degree starts from scratch, from the quadratic certificate of the linearization and, for systems with an input, the LQR controller. In the level step, $V$ is fixed, and the largest feasible level is found by bisection to a relative tolerance of $2\,\%$ ($1\,\%$ for the time-dependent systems). In the $V$ step, the level and the multipliers of $\rho - V_q$ are fixed, and $V$ maximizes $r$ such that the ellipsoid $\{x : x^\top P_0 x \le r\}$ lies in the reported region, with $P_0$ the quadratic part of the initial certificate. We keep the iterate whose certified region is the largest under our volume estimator.

\textbf{Systems with a Control Input.} For the pendulum with an elastic wall and both car models, SOS designs the controller together with the certificate. The controller is a polynomial of degree $3$ without a constant term, initialized with the LQR gain. The input limits are imposed as $u_{\max} \pm u(x) \ge 0$ on $\mathcal{S}_q$, so the saturation never acts there and the polynomial model coincides with the saturated plant. The pendulum is treated in discrete time as two exact affine cells, separated by the wall at the angle $q = d$, and each cell must satisfy $V(x^+) \le (1 - \kappa) V(x)$ and $x^+ \in \mathcal{D}$. Since $V(x^+)$ is not linear in the controller coefficients, a separate controller step solves a linearization in the change of the controller within a trust region. A new controller is kept only if the exact level step then certifies at least the previous level. The car is control-affine, so its controller coefficients enter the level step as free variables~\citep{jarvis2003some}. Its non-polynomial terms are replaced by auxiliary variables with relations that hold on $\mathcal{D}$. With $\phi = \psi_e + \beta \in [-3, 3]$, the variable $s = \sin\phi$ satisfies $\phi(\phi - s) \ge 0$, $\phi(s - \phi + \phi^3/6) \ge 0$, and $1 - s^2 \ge 0$. In the full model, $c = \cos\phi$ lies between $1 - \phi^2/2$ and $1 - \phi^2/2 + \phi^4/24$ with $s^2 + c^2 = 1$, and $v_\iota = 1/(v_{\mathrm{ref}} + v_e)$ satisfies $v_\iota (v_{\mathrm{ref}} + v_e) = 1$. Since these relations hold for the true dynamics, the SOS conditions are sound for the true car.

\textbf{Time-dependent Systems.} The timer is scaled to $w = 2\tau/T - 1 \in [-1, 1]$ and the state to the unit box. The certificate $V_q(x, w)$ is a polynomial of total degree $2d$ whose monomials all have degree at least $2$ in $x$, so that $V_q(0, w) = 0$ and $\nabla_x V_q(0, w) = 0$ for every timer value. The flow condition becomes $\partial_\tau V_q + \nabla_x V_q^\top f_q \le -\kappa V_q$, and the condition at a switch or impulse becomes $V_{q'}(G(x), 0) \le V_q(x, T)$, without a margin. The reported region is $\bigcap_{\tau} \{x \in \mathcal{D} : V_q(x, \tau) \le \rho\}$. For the periodically switched linear pair, our result is global. For each degree, a single feasibility program therefore asks for positivity, flow decrease, and the switch condition on all of $\mathbb{R}^2$ and for every timer value, with multipliers only for $1 - w^2 \ge 0$. Feasibility proves global exponential stability, and no level or alternation is needed. For the impulsive systems, the conditions are imposed on the box and the level set as above, starting from the classical clock-dependent certificate of the linearization. Where the flow cannot point into $\mathcal{D}$, our condition requires $V > \rho$ on that face, and this is what we impose. This happens for $\dot x = \sinh x$ on both faces, and for the pendulum at $\theta = \pm\pi$, where the two faces describe the same state and demand opposite signs of $\omega$. Non-polynomial flows are recast exactly with auxiliary variables \citep{papachristodoulou2005analysis}. For $\dot x = \sinh x$, the variables $S = \sinh x$ and $C = \cosh x - 1$ satisfy $C^2 + 2C = S^2$, $C \ge 0$, $\dot S = (C + 1) S$, and $\dot C = S^2$, and the box $|x| \le X$ becomes $C \le \cosh X - 1$. The impulse $x \mapsto x/2$ is written in the corresponding variables of $x/2$. For the pendulum, $s = \sin\theta$ and $c = 1 - \cos\theta$ satisfy $s^2 + c^2 = 2c$, $\dot s = (1 - c)\,\omega$, $\dot c = s\,\omega$, and $\dot\omega = -s$, and the impulse leaves $(s, c)$ unchanged. Every condition is imposed modulo these relations, that is, exactly on the image of the box, and $V$ is a polynomial in the auxiliary variables and $w$.

\paragraph{\citet{chen2021learning}.}
This work learns Lyapunov functions for discrete-time hybrid systems in piecewise-affine, linear-complementarity or mixed-logical form, including closed loops with a given ReLU network controller. The Lyapunov function is a quadratic form in a lifted state, $V(x) = z(x)^\top P z(x)$ with $z(x) = [x, f(x), \ldots, f^{(k)}(x)]$, which is quadratic for $k = 0$ and piecewise quadratic for $k = 1$. It must satisfy $P \succ 0$ and the decrease $V(f(x)) - V(x) < 0$ on a region of interest minus a small box around the origin. There is no decrease margin beyond a numerical tolerance of $10^{-8}$. For a fixed state $x$, the decrease $V(f(x)) - V(x) = \langle D(x), P \rangle$, with $D(x) = z(f(x))\, z(f(x))^\top - z(x)\, z(x)^\top$, is linear in $P$. Each state therefore imposes one linear inequality on $P$, and the valid matrices form a convex set, the intersection of infinitely many half-spaces, one per state. The learner and the verifier together implement the analytic center cutting-plane method (ACCPM), which searches this set like a bisection in many dimensions. The learner keeps a localization set of matrices that are still possible, initially $\{0 \preceq P \preceq I\}$. In every iteration, it proposes the analytic center of this set, the point that maximizes the product of its distances to all the constraints, i.e.\ the minimizer of $-\sum_j \log(-\langle D(x_j), P \rangle) - \log\det P - \log\det(I - P)$. The verifier, which acts as the cutting-plane oracle, then searches globally for a state at which the decrease fails. It solves a mixed-integer quadratic program (MIQP) with Gurobi, in which the ReLU network and the piecewise dynamics are encoded with binary variables. If there is no such state, the candidate is a valid certificate. Otherwise, the counterexample $x_j$ yields the inequality $\langle D(x_j), P \rangle \le 0$, which every valid $P$ satisfies but the candidate violates. Adding this cutting plane to the localization set removes the candidate and every matrix beyond it. When the set of valid matrices contains a ball of radius $r$, the number of iterations is bounded by $O\big(((k+1)n_x)^3/r^2\big)$, with $n_x$ the state dimension. When no valid matrix exists, the paper gives no such bound. Non-existence is shown only once the localization set becomes empty, and the region of interest is then reduced. In their experiments, the largest scaling $\gamma$ of the region of interest that can be certified is found by bisection. Their code, controller and region of interest are not released, so we reimplement the method following their paper and its setup for the pendulum with an elastic wall. A hybrid MPC controller (horizon 10, $Q = I$, $R = 1$) provides the training data on a $40 \times 40$ grid of states. A ReLU controller with two hidden layers of 20 units is first trained to imitate it, with four random seeds, and then kept fixed. Their method then learns the certificate for the resulting closed loop for $k = 0$ and $k = 1$. Under our conditions, the certified level is found with a modified version of their verifier. The MIQP is solved on $\{x \in \mathcal{D} : V(x) \le \rho\}$ with our decrease margin and invariance condition, instead of on the region of interest, and the largest certified $\rho$ is found by bisection.

\paragraph{\citet{huang2025stability}.}
This work certifies the practical stability of continuous-time switched nonlinear systems with state-dependent switching, in which the system may switch from mode $q$ to mode $q'$ while its state lies in a given switching region $J_{q \to q'}$, by neural multiple Lyapunov functions. Each mode $q$ has its own function $V_q(x) = \tanh(\phi_q(x)) - \tanh(\phi_q(0))$, with $\phi_q$ a network with one hidden layer of 15 tanh units and a linear output, so that $V_q(0) = 0$ by construction. The functions must satisfy $V_q(x) > 0$ and $\nabla V_q(x)^\top f_q(x) \le 0$ for every mode on a domain $\Omega$, and $V_{q'}(x) \le V_q(x)$ on every switching region, so that no switch increases the value of the active function. The domain is a ball around the origin with a smaller ball around the origin removed. Because the conditions are not required inside this smaller ball, the certificate shows only that trajectories enter the smaller ball and remain in it, which is practical stability. The functions are trained in a counterexample-guided loop. The learner minimizes, by gradient descent on a finite set of sampled states, the loss 
\begin{equation*}
    3 \sum_q \big( \mathbb{E}\,[\max(-V_q, 0)] + \mathbb{E}\,[\max(\nabla V_q^\top f_q + \eta, 0)] \big) + \sum_{q \to q'}
\mathbb{E}\,[\max(V_{q'} - V_q, 0)],
\end{equation*}
whose terms penalize violations of positivity, of the decrease with the training margin $\eta = 0.03$, and of the switching condition. The positivity and decrease terms carry the weight $3$. The switching term is averaged over states sampled in the switching regions. In their code, every ten training steps, the verifier, the SMT solver dReal, checks positivity and decrease of each $V_q$ on the domain, and each switching condition only on its own switching region. Identified counterexamples are added to the training set. The loop stops when dReal finds no counterexample, or without a certificate after $8000$ training steps. We run their published code for the three-mode example with its setup (the domain $0.15 \le \|x\| \le 3$, uniform training samples in the box $[-3, 3]^2$ and in the switching regions, and dReal with $\delta = 10^{-2}$), with four random seeds.

\newpage
\section{Details of LyapEvolve}
\label{app:framework_details}

\subsection{LLM Prompt Construction and Program Generation}
\label{app:prompt}
We demonstrate the input prompts given to the LLM and the programs it returns. Each query to the LLM is a chat with two messages (Table~\ref{tab:prompt-components}). The \emph{system message} holds the system context. It is generated once per plant and is the same for every query of a run. The \emph{user message} holds the adaptive context. It is rebuilt for each sampled parent from the archive record of that parent. We use the Van der Pol oscillator as one demonstrating example in this section, and below the boxes reproduce the text that the LLM receives. 

\begin{table}[ht]
\centering\small
\caption{Components of the prompt $\mathcal{P}_i$. At Iteration 1 the archive holds only the warm start solution (no warm start program for time-dependent switched system), which is then the parent of every prompt.}
\label{tab:prompt-components}
\setlength{\promptcolw}{\linewidth-\widthof{(adaptive context)}-\widthof{Worst violations}%
  -\widthof{Notation}-6\tabcolsep}
\begin{tabular}{@{}l l p{\promptcolw} l@{}}
\toprule
Message & Block & Content & Notation \\
\midrule
System message & Role & Expert in nonlinear control. Programs are formally verified, and the certified ROA is the score & \\
(system context) & Plant & Time class, state and input, input limits, $\mathcal{D}$, certified set, dynamics, $\kappa$ & $f$, $\mathcal{D}$, $\kappa$ \\
& Interface & Required definitions and admissible operations & $V_\theta$, $\pi_\phi$ \\
& Scoring & Conditions on $\mathcal{S}_\rho$, evaluation stages, reward and complexity factor, design hints & $R$ \\
& Example & A complete program for a different, scalar plant & \\
\midrule
User message & Parent & Parent program with its refined coefficients & $(V_\theta, \pi_\phi)$ \\
(adaptive context) & Metrics & Reward, levels, volumes, complexity, and formal-verification calls of the parent & $R$, $\hat{\rho}$, $\rho^\star$ \\
& Limiting points & Up to six violations with the smallest $V$: location, condition, magnitude, saturated inputs & $\mathcal{X}_{\mathrm{viol}}$ \\
& Worst violations & Minimizers of the decrease margin just above $\hat{\rho}$ found by PGD & $\mathcal{X}_{\mathrm{viol}}$ \\
& Task & Exploitation or exploration template (Prompt~\ref{box:modes}) & \\
& Archive & Three best programs with reward, volume, level, complexity, and idea & $\mathcal{A}_t$ \\
& Answer & Reminder of the output format & \\
\bottomrule
\end{tabular}
\end{table}

\paragraph{System Context.}
Prompt~\ref{box:system} is the system message for the Van der Pol oscillator. The plant block is generated from the plant
definition, with the dynamics printed by SymPy, so a single template serves all benchmarks. Across time classes, only the plant
block, the decrease condition, and short class-specific notes change. For hybrid plants, the notes describe per-mode certificates
and policies. For output-feedback plants, they describe policies of the measurements or observer states.

\begin{promptbox}[label={box:system}]{pnavy}{System message (system context), controlled Van der Pol oscillator}
\begin{PromptVerbatim}
You are an expert in nonlinear control and Lyapunov stability. You propose closed-form Lyapunov
functions and control policies as small Python programs; a formal verifier certifies them and the
certified region of attraction is the score.

\phead{## Plant}
System 'vanderpol_u': controlled Van der Pol oscillator (mu = 1) in continuous time; the
uncontrolled origin is unstable (negative damping near 0), the input |u| <= 1 must stabilise it
Form: continuous time, dx/dt = f(x, u).
State x = (x1, x2), n = 2.
Input u = (u), |u_j| <= [1.0] (the evaluator saturates pi(x) itself).
Region of interest \pDom{}: |x1| <= 6.0, |x2| <= 8.5.
Certified set: \pSet{} = \{x in \pDom{} : V(x) <= \pRho{}\}.  \pSet{} may touch the boundary of \pDom{}; every state of \pSet{}
must map into \pDom{}.
Dynamics (SymPy):
  x1' = x2
  x2' = u - x1 - 1.0*x2*(x1**2 - 1)
Decrease margin \pKappa{} = 0.01.

\phead{## Candidate program interface (mandatory)}

Reply with two sentences describing the structural idea, then exactly ONE ```python code block
that defines:

    from lyapenv.dsl import *          # sin, cos, tanh, exp, sq, norm2, sat, ... work on every
                                       # backend
    theta0 = [...]                     # initial numeric values of the certificate parameters
                                       # (floats)
    phi0 = [...]                       # initial numeric values of the policy parameters (floats);
                                       # [] if the plant has no input
    param_spec = \{"theta_bounds": [lo, hi], "phi_bounds": [lo, hi], "refine": True\}   # optional
    def V(x, theta): ...               # x is a list of n state scalars, theta the parameter list;
                                       # return ONE scalar
    def pi(x, phi): ...                # return a LIST of m input scalars (pre-saturation); the
                                       # evaluator saturates to the input limits

Rules: V(0) = 0 with a positive-definite Hessian at 0; pi(0) = 0.  V and pi may be ANY
continuously differentiable combination of + - * (and integer powers) and the functions sin, cos,
tanh, exp from lyapenv.dsl: these are the operations the formal verifier bounds.  No other
imports, no loops over data, no randomness, no I/O.  Prefer few parameters with physical meaning.
Do not use sat() inside pi (the evaluator applies it).  Avoid division by expressions that depend
on the state, sqrt, log, abs, max and min (not bounded tightly, or not differentiable).

\phead{## How candidates are scored}

The plant is in CONTINUOUS time.  The certified set is \pSet{} = \{x in \pDom{} : V(x) <= \pRho{}\}; \pSet{} may touch the
boundary of \pDom{}.  Conditions for every x in \pSet{} (outside a tiny ball around the origin):  the Lie
derivative  grad V(x) . f(x, sat(pi(x))) <= -\pKappa{} V(x)  (V decreases along the flow at a relative
rate of at least \pKappa{} per unit time),  V(x) > 0,  and on the faces of \pDom{} where V <= \pRho{} the
closed-loop vector field points INTO \pDom{} (the component of f along the outward normal is negative),
so that no trajectory of \pSet{} leaves \pDom{}.

1. Static gate: V(0)=0, Hessian of V positive definite, pi(0)=0, closed-loop linearization stable
   with decrease margin \pKappa{}.
2. Sampled check: quasi-random points of \pDom{} and a projected-gradient falsifier on the level set (in
   the state coordinates) find the largest empirical level \pRhoHat{} at which the conditions hold.
   Parameters may then be refined numerically from theta0/phi0.
3. Formal verification (alpha-beta-CROWN branch and bound over the state box) of the three
   conditions on \pSet{}: the first call is at \pRho{} = 0.98 \pRhoHat{} in two and three dimensions and at 0.875
   \pRhoHat{} from four dimensions on; a failed call lowers the level (by  5 \%) and the call is repeated, 
   at most 4 calls. The verifier bounds V, its gradient (computed symbolically) and the closed-loop 
   vector field with linear relaxations, so polynomial, sin/cos, tanh and exp terms are all handled; 
   a V that is smooth and not too oscillatory bounds tightly.
Reward R = (certified volume of \pSetStar{} / warm start's volume) x complexity factor.  The warm start's
volume counts as 1.  An unverified candidate's score is scaled by 0.5.  Larger certified region =
better, but only with a form that stays simple:

  C_V   = operations in the non-quadratic part of V (SymPy count_ops after the quadratic form x^T
          P x is removed; the quadratic form itself is free, whatever its size)
  C_dV  = operations in the non-quadratic part of the decrease expression grad V(x) . f(x, pi(x)).
          It grows with the non-quadratic terms of V, with the number of states they involve, and
          with the size of pi, because pi enters f
  complexity factor = 1 / (1 + excess),   excess = max(0, C_V / 40 - 1) + max(0, C_dV / 104 - 1)

Inside the allowances (C_V <= 40, C_dV <= 104) the factor is 1.  At twice an allowance the score
is halved.  The factor mirrors the verifier: of 686 earlier candidates it could
decide 96 % inside the allowances, 57 % at one allowance of excess and 11 % beyond two. Rough
costs: a polynomial term such as x**4 or x**2*y**2 adds 3-4 to C_V, a term with (1 - cos(angle))
or sin(angle) about 8; C_dV adds, for every appearance of a state in those terms, the size of that
state's derivative expression (more if pi is large).
What enlarges the region: a policy that keeps the decrease condition valid farther from the origin
(gain scheduling, smooth saturation such as tanh, feedback of sin/cos of angles, compensation of
the nonlinear terms of the plant) TOGETHER with a V whose level sets follow the closed-loop flow
(cross terms, energy-like terms such as 1 - cos(angle), higher-order terms). Changing only V
around a fixed linear policy is limited by where that policy stops working.

\pnote{[... four rules of thumb (written for plants with four or more states): keep a stabilizing linear}
\pnote{feedback near the origin; keep V positive on all of \pDom{}; prefer the simplest form that repairs a}
\pnote{reported violation; only the top-performing candidates of a generation reach the formal verifier ...]}

\phead{## Worked example on a DIFFERENT plant (scalar dx/dt = -x + x^3, no input)}

Idea: the energy-like V = x^2 decreases for |x| < 1, so the certifiable level set is any \{x^2 <=
\pRho{}\} with \pRho{} < 1.

```python
from lyapenv.dsl import *
theta0 = [1.0]
phi0 = []
def V(x, theta):
    return theta[0] * x[0] ** 2
def pi(x, phi):
    return []
```
\end{PromptVerbatim}
\end{promptbox}

\paragraph{Adaptive Context.}
Prompt~\ref{box:user} shows the user message for one parent program under the exploitation template. This parent is the same
program illustrated in Section~\ref{subsec:qualitative}. The diagnostics locate the obstruction. All limiting points lie on the faces
$x_1 = \pm 6$, where the input saturates and the closed-loop flow leaves $\mathcal{D}$. The level set therefore cannot grow beyond
$V(\pm 6, 0) \approx 96$. The reply in Prompt~\ref{box:reply} answers exactly this diagnosis.

\begin{promptbox}[label={box:user}]{pgreen}{User message (adaptive context), exploitation template}
\begin{PromptVerbatim}
\phead{## Parent program}
```python
from lyapenv.dsl import *
theta0 = [0.109, 0.355, 0.814, 0.0714, 0.41, 0.194, -0.89, 0.0558]
phi0 = [0.28, -3.9]
def V(x, theta):
    x1, x2 = x[0], x[1]
    quad = theta[0] * x1**2 + theta[1] * x1 * x2 + theta[2] * x2**2
    quart = theta[3] * x1**4 + theta[4] * x1**2 * x2**2 + theta[5] * x2**4 + theta[6] * x1 * x2**3
    return quad + quart + theta[7] * x1**2 * x2**4
def pi(x, phi):
    return [phi[0] * x[0] + phi[1] * x[1]]
```

Parent metrics: R=24.06, verified=True, \pRhoStar{}=94.48, vol(\pSetStar{})/vol(\pDom{})=0.3649, \pRhoHat{}=96.41,
vol(\pSetHat{})/vol(\pDom{})=0.368, backend='abcrown', reason='certified'

Complexity: C_V = 19 (allowance 40), C_dV = 39 (allowance 104), 5 non-quadratic term(s) in V,
policy size 3 operations; complexity factor 1.00 (inside the allowances).  Formal verification: 1
call(s), 1 proven, 0 undecided; certified level 94.48 is 0.98 of the empirical level 96.41.

Points that LIMIT the parent's level (x = (x1, x2)): the violations with the smallest V; the
certified level cannot pass them.
  x = [-6.0, 0.0]: box condition violated by 3.3e-09 (V = 96.41), saturated: u
  x = [-6.0, 0.0]: box condition violated by 1.42e-08 (V = 96.41), saturated: u
\pnote{[... 3 further points on the faces x1 = -6 and x1 = 6, also with V = 96.41 ...]}

\phead{## Task}
Improve the parent: enlarge its certified region by repairing the violations above, with the
simplest form that does it (C_V and C_dV inside their allowances).

\phead{## Best archive entries so far}
1. R=24.06 vol(\pSetStar{})/vol(\pDom{})=0.3649 \pRhoStar{}=94.48 C_V=19 C_dV=39 complexity_factor=1.00: Replace the
   tanh policy with a simple linear law and add x1^4, x1^2 x2^2, x2^4 and the odd cross term x1
   x2^3 to V.
\pnote{[... the program of entry 1, then entries 2 and 3 in the same format ...]}

Answer with two sentences of idea, then exactly one ```python code block.
\end{PromptVerbatim}
\end{promptbox}

\paragraph{Exploitation and Exploration Templates.}
Parents are drawn from the archive by rank-weighted sampling. For each drawn parent, the user message follows the exploitation
template with probability $0.75$ and the exploration template with probability $0.25$. The two templates differ only in the task
block (Prompt~\ref{box:modes}). The parent, its diagnostics, and the archive are shown in both. Exploitation asks for a targeted
repair of the reported violations within the complexity allowances. Exploration asks for a new functional form and uses the parent
only as inspiration.

\begin{promptbox}[label={box:modes}, breakable=false]{pnote}{Task block of the two templates (all other blocks are identical)}
\begin{tcbraster}[raster columns=2, raster equal height, raster column skip=6pt]
\begin{taskbox}[title={Exploitation (probability 0.75)}]{pgreen}
\begin{PromptVerbatim}
\phead{## Task}
Improve the parent: enlarge its certified
region by repairing the violations above,
with the simplest form that does it (C_V and
C_dV inside their allowances).
\end{PromptVerbatim}
\end{taskbox}
\begin{taskbox}[title={Exploration (probability 0.25)}]{porange}
\begin{PromptVerbatim}
\phead{## Task}
Propose a structurally different candidate
for this plant (new functional form), using
the parent only as inspiration.
\end{PromptVerbatim}
\end{taskbox}
\end{tcbraster}
\end{promptbox}

\paragraph{Output Format.}
The LLM is asked to answer with two sentences that describe the structural idea, followed by exactly one Python code block that
defines the objects of Table~\ref{tab:program-interface}.

\begin{table}[ht]
\centering\small
\caption{Objects that a candidate program must define. $V$ and $\pi$ may combine $+$, $-$, $\times$, integer powers, and the
functions \texttt{sin}, \texttt{cos}, \texttt{tanh}, and \texttt{exp} of the program library. The library evaluates the same program
with NumPy, PyTorch, or SymPy, and $\alpha,\beta$-CROWN bounds all of its operations.}
\label{tab:program-interface}
\setlength{\promptcolw}{\linewidth-\widthof{\texttt{V(x, theta)}}-\widthof{function $\to$ list of $m$ scalars}%
  -4\tabcolsep}
\begin{tabular}{@{}l l p{\promptcolw}@{}}
\toprule
Name & Type & Meaning \\
\midrule
\texttt{theta0} & list of floats & initial certificate coefficients $\theta^{(0)}$ \\
\texttt{phi0} & list of floats & initial policy coefficients $\phi^{(0)}$, empty for plants without input \\
\texttt{param\_spec} & dict (optional) & bounds on $\theta$ and $\phi$, and whether to refine them \\
\texttt{V(x, theta)} & function $\to$ scalar & certificate $V_\theta(x)$, with $V(0) = 0$ and a positive-definite Hessian at $0$ \\
\texttt{pi(x, phi)} & function $\to$ list of $m$ scalars & policy $\pi_\phi(x)$ before saturation, with $\pi(0) = 0$. The evaluator applies the input limits \\
\bottomrule
\end{tabular}
\end{table}

The two sentences before the code block are stored as the idea of the program and shown with it in later archive listings. If a
reply contains more than one code block, only the last one is used as the program. Before evaluation, the program is checked
statically. It may import only the program library and \texttt{math}. Constructs such as \texttt{exec}, \texttt{eval}, file access,
\texttt{while} loops, classes, and exception handling are rejected. The objects \texttt{V}, \texttt{pi}, \texttt{theta0}, and
\texttt{phi0} must be defined at module level, and \texttt{V} and \texttt{pi} must take exactly two arguments. A reply that fails
these checks receives zero reward. Replies are sampled from \llmname{} at temperature $1.0$, with a reasoning budget of $8{,}000$
tokens and at most $12{,}000$ completion tokens. Each iteration draws $8$ parents and $4$ replies per parent.
Prompt~\ref{box:reply} shows the reply to the parent of Prompt~\ref{box:user}, which adds the $x_1^6$ term discussed in
Section~\ref{subsec:qualitative}.

\begin{promptbox}[label={box:reply}]{porange}{LLM reply to the parent of Prompt~\ref{box:user} (exploitation)}
\begin{PromptVerbatim}
The parent's certified level is capped by box-condition violations at x₁ = ±6, where the level set
touches the boundary; adding a small positive x₁⁶ term to V pinches the level set away from the
x₁-boundary without altering its shape near the origin, letting the certified region extend
further in the x₂ and cross directions. I keep the same two-parameter linear policy and
quadratic-plus-quartic base, so the complexity stays well inside both allowances.

```python
from lyapenv.dsl import *
theta0 = [0.109, 0.355, 0.814, 0.0714, 0.41, 0.194, -0.89, 0.0558, 0.005]
phi0 = [0.28, -3.9]
def V(x, theta):
    x1, x2 = x[0], x[1]
    quad = theta[0] * x1**2 + theta[1] * x1 * x2 + theta[2] * x2**2
    quart = theta[3] * x1**4 + theta[4] * x1**2 * x2**2 + theta[5] * x2**4 + theta[6] * x1 * x2**3
    return quad + quart + theta[7] * x1**2 * x2**4 + theta[8] * x1**6
def pi(x, phi):
    return [phi[0] * x[0] + phi[1] * x[1]]
```
\end{PromptVerbatim}
\end{promptbox}

\subsection{Numerical Evaluation and Formal Verification}

\paragraph{Formal Verification Conditions.}
Here we explicitly formulate the conditions verified by $\alpha,\beta$-CROWN. Consider a Lyapunov function
$V: \mathcal{D} \to \mathbb{R}$, where $\mathcal D=\prod_{i=1}^n[-d_i,d_i]$, and the closed loop with
$u=\operatorname{sat}(\pi(x))$. Let $\mathcal S_\rho=\{x\in\mathcal D: V(x)\le\rho\}$,
$\mathcal H=\{x: |x_i|<10^{-3}d_i,\ i=1,\dots,n\}$, and $\alpha = 10^{-3} \lambda_{\min}(P)$, $P = \frac{1}{2}\nabla^2 V(0)$.
For discrete time system $x_{t+1} = g_\pi(x_t)$, the checking conditions are:
\begin{align*}
    V(x) &\geq \alpha \|x\|_2^2, &&\forall x \in \mathcal{S}_{\rho} \setminus \mathcal H, \\
    V(g_\pi(x))  &\leq (1 - \kappa) V(x), && \forall x \in \mathcal{S}_{\rho} \setminus \mathcal H, \\
    |g_{\pi,i}(x)| &\leq d_i,\quad i=1,\dots,n, && \forall x \in \mathcal{S}_{\rho} \setminus \mathcal H,
\end{align*}
where $\kappa = 0.001$. For a continuous-time system $\dot{x} = f_\pi(x)$, the checking conditions are:
\begin{align*}
    V(x) &\geq \alpha \|x\|_2^2, &&\forall x \in \mathcal{S}_{\rho} \setminus \mathcal B, \\
    \nabla V(x) \cdot f_\pi(x)  &\leq - \kappa V(x), && \forall x \in \mathcal{S}_{\rho} \setminus \mathcal B, \\
    \max_{i\in I_\partial(x)}\{\operatorname{sgn}(x_i)f_{\pi,i}(x)  + \delta_\partial\} &\leq  0, && \forall x \in \mathcal{S}_{\rho} \cap \partial \mathcal{D},
\end{align*}
where $I_\partial(x)=\{i: |x_i|=d_i\}$, $\kappa = 0.01$ and $\delta_\partial=10^{-6}$. The box $\mathcal B$ is excluded from the verification and covered by a linearization check at the origin.

For the hybrid system \eqref{eq:hybrid_dynamics} with state $\xi=(x,\zeta)\in\mathbb R^n\times\mathcal Z$, let
$\mathcal B=\prod_{i=1}^n[-d_i,d_i]$, $\mathcal D=\mathcal B\times\mathcal Z$,
$\mathcal S_\rho=\{\xi\in\mathcal D : V(\xi)\le\rho\}$, and
$\mathcal H_{\mathcal Z}=\mathcal H\times\mathcal Z$ with $\mathcal H=\{x : |x_i|<10^{-3}d_i,\ i=1,\dots,n\}$.
Let $\alpha=10^{-3}\min_{\zeta\in\mathcal Z}\lambda_{\min}(P_\zeta)$, $P_\zeta=\tfrac12\nabla_x^2V(0,\zeta)$.
The checking conditions are:
\begin{align*}
  V(\xi) &\ge \alpha\|x\|_2^2, &&\forall\,\xi\in(C\cap\mathcal S_\rho)\setminus\mathcal H_{\mathcal Z},\\
  \langle\nabla V(\xi),f_\pi(\xi)\rangle &\le -\kappa V(\xi), &&\forall\,\xi\in(C\cap\mathcal S_\rho)\setminus\mathcal H_{\mathcal Z},\\
  \max_{i\in I_\partial(x)}\bigl\{\operatorname{sgn}(x_i)\,[f_{\pi,x}(\xi)]_i+\delta_\partial\bigr\} &\le 0,
      &&\forall\,\xi=(x,\zeta)\in C\cap\mathcal S_\rho,\ x\in\partial\mathcal B,\\
  V(g_\pi(\xi)) &\le (1-\kappa_J)\,V(\xi), &&\forall\,\xi\in(D\cap\mathcal S_\rho)\setminus\mathcal H_{\mathcal Z},\\
  g_\pi(\xi) &\in \mathcal D\cap(C\cup D), &&\forall\,\xi\in(D\cap\mathcal S_\rho)\setminus\mathcal H_{\mathcal Z},
\end{align*}
where $I_\partial(x)=\{i : |x_i|=d_i\}$, $\kappa=0.01$, $\delta_\partial=10^{-6}$, and $\kappa_J=0.01$
($\kappa_J=0$ for the timer-triggered systems).

\subsection{Adaptive Archive}
\paragraph{Parent Program Selection:}
Parent programs are sampled with probabilities $p_i=w_i/\sum_{j=1}^n w_j$, where $w_i=0.05+(n-i)/n$, $i$ denotes the reward rank, and $n=|\mathcal A_i|$ denotes the size of adaptive archive, i.e. how many programs are stored in $\mathcal{A}_t$. This selection strategy favors high-performing programs while maintaining opportunities to explore lower-ranked candidates.

\newpage
\section{Detailed Experimental Results}

In this section, we report the best certificate--controller pair over the four seeds for each benchmark of Appendix~\ref{app:dynamics} (Table~\ref{tab:three_part_comparison} reports the mean over seeds), together with the number of iterations and the runtime of the search.

\subsection{Discrete-time Systems}

Table~\ref{tab:cost-dt} presents the cost of the search for each discrete-time system. Every run starts from the LQR warm start (with the Kalman observer for the output-feedback quadrotor) and evaluates $32$ programs per generation (8 parent programs in each generation and $4$ replies are sampled from each parent). Below is the best certificate-controller pair discovered for each test benchmark. 

\begin{table}[ht]
\centering\small
\caption{Number of generations and generation runtime of the discrete-time benchmarks. Generation runtime is measured from the start of a run to the end of its last generation, shown as the mean $\pm$ the standard deviation over the four seeds.}
\label{tab:cost-dt}
\begin{tabular}{@{}l c c@{}}
\toprule
System & Generations &  Runtime (h) \\
\midrule
Path tracking, $|s|\le0.84$ (2D)       & 30 & $4.3\pm0.1$ \\
Path tracking, $|s|\le0.5$ (2D)        & 30 & $4.5\pm0.1$ \\
Cart-pole (4D)                         & 30 & $6.8\pm0.3$ \\
Planar quadrotor, state feedback (6D)  & 30 & $9.7\pm0.2$ \\
Planar quadrotor, output feedback (8D) & 15 & $12.3\pm3.2$ \\
\bottomrule
\end{tabular}
\end{table}

\paragraph{Path tracking.}
For $|s|\le0.84$, the best program is
\begin{align*}
u &= -0.84\tanh(d_e)-1.68\,\theta_e-0.26\sin\theta_e,\\
V(d_e,\theta_e) &= 9.72\,d_e^2+15.5\,d_e\theta_e+13.2\,\theta_e^2+13.6\,d_e(\theta_e-\sin\theta_e)\\
     &\quad+0.28\,d_e^4+1.08\,d_e^2\theta_e^2+0.74\,d_e^2\sin\theta_e-0.28\,d_e\sin\theta_e .
\end{align*}
The policy bounds the cross-track feedback with $\tanh$, and the certificate adds trigonometric and quartic terms
to a quadratic form. For $|s|\le0.5$, the best program is
\begin{align*}
u &= 0.80\tanh \bigl((-0.72\,d_e+0.55\sin\theta_e-2.48\,\theta_e)/0.80\bigr),\\
V(d_e,\theta_e) &= 4.5\,(d_e+1.6\,\theta_e)^2+18.0\,(1-\cos\theta_e)+0.10\,d_e^4+0.012\,d_e^6\\
     &\quad+1.30\,d_e\sin\theta_e-0.29\,d_e^2\theta_e^2 .
\end{align*}
Here the policy passes a linear law in $(d_e,\sin\theta_e,\theta_e)$ through a smooth saturation, and the
certificate contains the pendulum-like energy term $1-\cos\theta_e$.

\paragraph{Cart-pole.}
The best program is
\begin{align*}
u &= \bigl[1.24\,p+3.87\,\dot p+(38.0\sin\theta+11.86\,\dot\theta)(1-0.084\,\dot p^2)\bigr](1-0.002\,\dot p^2)\\
     &\quad-2.47\,\dot p^3-1.63\,p^2\dot p-0.5\,\dot p\,\dot\theta\sin\theta,\\
V(p,\dot p,\theta,\dot\theta) &= 61.18\,p^2+72.64\,p\dot p+326.23\,p\theta+103.43\,p\dot\theta+68.91\,\dot p^2
             +552.35\,\dot p\theta\\
     &\quad+179.32\,\dot p\dot\theta+1357.32\,\theta^2+835.33\,\theta\dot\theta+134.30\,\dot\theta^2\\
     &\quad+(24.21+6.42\,p^2)(1-\cos\theta).
\end{align*}
The certificate adds the pole's potential-energy term $1-\cos\theta$ to a full quadratic form, with a weight that
grows with the cart position $p$, and the policy schedules its angle feedback on the cart velocity $\dot p$.

\paragraph{Planar quadrotor, state feedback.}
The best program is
\begin{align*}
u_1 &= 0.965\,x-1.65\,y-3.94\sin\theta+0.94\,\dot x-0.86\,\dot y-0.74\,\dot\theta,\\
u_2 &= -0.978\,x-1.58\,y+3.64\sin\theta-0.78\,\dot x-0.85\,\dot y+0.725\,\dot\theta,\\
V(x,y,\theta,\dot x,\dot y,\dot\theta) &= Q(x,y,\theta,\dot x,\dot y,\dot\theta)+254.4\,x^4+260.0\,y^4+8.93\,x^2\theta^2,
\end{align*}
where $Q$ is a full quadratic form in the six states. The policy is linear in the states, with
$\sin\theta$ in place of $\theta$, and the certificate adds quartic terms in the positions to the quadratic form.

\paragraph{Planar quadrotor, output feedback.}
With the estimate written as $\hat s=(\hat y,\hat\theta,\hat{\dot y},\hat{\dot\theta})$, the best program is
\begin{align*}
u_1 &= -0.85\,\hat y-0.50\tanh\hat\theta-1.0\,\hat{\dot y}-0.50\tanh\hat{\dot\theta},\\
u_2 &= -0.85\,\hat y+0.50\tanh\hat\theta-1.0\,\hat{\dot y}+0.50\tanh\hat{\dot\theta},\\
\ell(\hat s,\nu) &= L\nu,\\
V(\xi) &= \xi^\top P\xi+520\,e_\theta^4+420\,e_\theta^2e_{\dot y}^2+340\,e_{\dot y}^2e_{\dot\theta}^2,
\end{align*}
where the observer gain $L$ (a Kalman gain) and the matrix $P$ are those of the warm start, unchanged. The policy
uses only the estimate $\hat s$, not the innovation $\nu$. The LLM re-tuned the controller gains (the LQR law has
$-0.69$, $-0.45$, $-0.90$, and $-0.46$), put $\tanh$ on the two angle channels, and added the three quartic terms
in the estimation error to $V$. The certified volume is $46\times$ that of the LQR and Kalman warm start
($5.6\times10^{-8}$).

\subsection{Continuous-time Systems}

Table~\ref{tab:cost-ct} shows the number of generations and the generation runtime for each continuous-time system. As in discrete time, every run starts
from the LQR warm start and evaluates $32$ programs per generation.

\begin{table}[ht]
\centering\small
\caption{Number of generations and generation runtime of the continuous-time benchmarks. Generation runtime is measured from the start of a run to the end of its last generation, shown as the mean $\pm$ the standard deviation over the four seeds.}
\label{tab:cost-ct}
\begin{tabular}{@{}l c c@{}}
\toprule
System & Generations &  Runtime (h) \\
\midrule
Controlled Van der Pol (2D) & 30 & $5.0\pm0.1$ \\
Cart-pole (4D)              & 30 & $6.7\pm0.1$ \\
Planar quadrotor (6D)       & 15 & $5.9\pm2.9$ \\
Ducted fan (6D)             & 15 & $6.5\pm0.6$ \\
\bottomrule
\end{tabular}
\end{table}

\paragraph{Van der Pol.}
The best program is:
\begin{align*}
u &= 0.03\,x_1-5.10\,x_2,\\
V(x_1,x_2) &= 0.017\,x_1^6+0.14\,x_1^4+1.12\,x_1^2x_2^2+0.22\,x_1^2\\
     &\quad-0.96\,x_1x_2^3+0.55\,x_1x_2+0.26\,x_2^4+1.06\,x_2^2 .
\end{align*}
The policy is almost a pure damping feedback on $x_2$, and the certificate is a polynomial of degree six whose
$x_1^6$ term raises $V$ on the faces $x_1=\pm6$ (Section~\ref{subsec:qualitative}).

\paragraph{Cart-pole.}
The best program is
\begin{align*}
u &= (1.20\,p+3.20\,\dot p+37.0\sin\theta+10.0\,\dot\theta)(1+1.5\sin^2\theta),\\
V(p,\dot p,\theta,\dot\theta) &= 2.20\,p^2+4.20\,p\dot p+12.64\,p\theta+5.07\,p\dot\theta+3.07\,\dot p^2
             +19.41\,\dot p\theta+8.15\,\dot p\dot\theta\\
     &\quad+57.43\,\theta^2+33.60\,\theta\dot\theta+6.34\,\dot\theta^2+12.0\,(1-\cos\theta)+0.05\,p^4 .
\end{align*}
The policy is a linear law with $\sin\theta$ in place of $\theta$, and its gain grows by up to a factor of $2.5$
as the pole tilts. The certificate adds the pole's potential-energy term $1-\cos\theta$ and a quartic term in $p$
to a full quadratic form.

\paragraph{Planar quadrotor.}
With $T$ and $\tau$ the common and differential parts of the two inputs, the best program is
\begin{align*}
\tau &= -0.47\,\dot\theta-4.30\tanh\theta+(0.33\,x+0.57\,\dot x)\cos\theta,\\
T &= (-0.10\,y-0.39\,\dot y)\cos\theta+1.65\tanh^2\theta,\\
u_1 &= T+\tau,\qquad u_2=T-\tau,\\
V(x,y,\theta,\dot x,\dot y,\dot\theta) &= Q(x,y,\theta,\dot x,\dot y,\dot\theta)+5.00\,(1-\cos\theta)
     +0.145\,\dot y^2(1-\cos\theta)\\
     &\quad+0.050\,\dot y\sin\theta+0.020\,y\sin\theta+0.0007\,y^4,
\end{align*}
where $Q$ is a full quadratic form in the six states whose largest terms are $9.83\,\theta^2$,
$-2.97\,\theta\dot x$, $-1.65\,x\theta$, $1.15\,\dot x^2$, $0.98\,x\dot x$, and $0.78\,x^2$. The differential
part $\tau$ produces the pitch torque and the common part $T$ the total thrust. Both pass the position feedback
through $\cos\theta$, and $T$ grows with $|\theta|$ through the term $1.65\tanh^2\theta$. The certificate adds
energy-like terms in $\theta$ to the quadratic form.

\paragraph{Ducted fan.}
The best program is
\begin{align*}
u_0 &= 1.20\,x+0.12\,y-4.10\,\theta+4.88\,\dot x-0.10\,\dot y-2.00\,\dot\theta-1.50\sin\theta,\\
u_1-mg &= -0.04\,x-0.48\,y-0.16\,\theta+0.22\,\dot x-3.30\,\dot y-0.04\,\dot\theta\\
     &\quad+5.10\,(1-\cos\theta)+0.45\,\dot\theta\sin\theta,\\
V(x,y,\theta,\dot x,\dot y,\dot\theta) &= Q(x,y,\theta,\dot x,\dot y,\dot\theta)+0.72\,(1-\cos\theta)
     +0.20\,\dot y^2(1-\cos\theta)+0.0015\,y^4,
\end{align*}
where $Q$ is again a full quadratic form, with largest terms $26.65\,\dot x^2$, $17.15\,\dot y^2$,
$-10.55\,\theta\dot x$, $8.50\,x\dot x$, $5.15\,\theta^2$, and $4.60\,y\dot y$. The lateral input $u_0$ is linear
apart from a $\sin\theta$ term. The main thrust $u_1$ adds trigonometric terms in $\theta$ to a linear law, among
them $5.10\,(1-\cos\theta)$, which raises the thrust as the fan tilts.

\subsection{Hybrid Systems}

Table~\ref{tab:cost-hy} provides the number of generations and the generation time on each hybrid benchmark. Every run evaluates $32$ programs per
generation.

\begin{table}[ht]
\centering\small
\caption{Number of generations and generation runtime of the hybrid benchmarks. Generation runtime is measured from the
start of a run to the end of its last generation, shown as the mean $\pm$ the standard deviation over the four seeds.}
\label{tab:cost-hy}
\begin{tabular}{@{}lcc@{}}
\toprule
System & Generations & Runtime (h) \\
\midrule
\multicolumn{3}{@{}l}{\emph{Piecewise affine}} \\
Pendulum with elastic wall (2D) & $30$ & $3.6 \pm 0.8$ \\
\midrule
\multicolumn{3}{@{}l}{\emph{State-dependent switching}} \\
Two-mode state-dependent switching (2D) & $30$ & $4.3 \pm 0.8$ \\
Three-mode state-dependent switching (2D) & $30$ & $9.1 \pm 0.5$ \\
\midrule
\multicolumn{3}{@{}l}{\emph{Time-dependent switching}} \\
Periodically switched linear pair, $T = 2.2$\,s (2D) & $1$--$5^{\dagger}$ & $0.48 \pm 0.35$ \\
Periodically switched linear pair, $T = 5$\,s (2D) & $1^{\dagger}$ & $0.17 \pm 0.01$ \\
Scalar impulsive system, finite escape (1D) & $2$--$18^{\ddagger}$ & $1.3 \pm 1.9$ \\
Impulsively damped Duffing oscillator (2D) & $30$ & $8.4 \pm 1.1$ \\
Scalar impulsive system, non-polynomial flow (1D) & $1$--$2^{\ddagger}$ & $0.34 \pm 0.13$ \\
Impulsively damped pendulum (2D) & $30$ & $12.0 \pm 3.6$ \\
\midrule
\multicolumn{3}{@{}l}{\emph{Arbitrary switching}} \\
Two-mode arbitrary switching (2D) & $30$ & $7.0 \pm 0.4$ \\
Car on dry/icy road (lateral, 4D) & $30$ & $7.7 \pm 1.5$ \\
Car on dry/icy road (full, 7D) & $15$ & $16.5 \pm 7.2$ \\
\bottomrule
\end{tabular}

\smallskip
\parbox{\linewidth}{\footnotesize $^{\dagger}$The run stops at the first certificate proven for all states, after at most 30 generations.\\
$^{\ddagger}$The run stops once the certified region reaches $0.841$ or $1.945$, about 97\% of the exact region of attraction.}
\end{table}

\paragraph{Inverted pendulum with an elastic wall.}
The best program is
\begin{align*}
u &= 5.3\tanh\!\bigl((-20.5\,q-12.3\,\dot q-15.0\,q\dot q)/5.3\bigr),\\
V(q,\dot q) &= (292.0\,q^2+64.5\,q\dot q+5.7\,\dot q^2)(1+18.5\,q^2+2.2\,q\dot q+2.7\,\dot q^2)
               -15.0\,q^2\dot q^2+56.0\,q^4 .
\end{align*}
The policy passes a feedback with a bilinear term $q\dot q$ through a smooth saturation at $5.3$, above the torque
limit $|u|\le4$, so the plant's saturation also acts. The certificate scales a quadratic form by a state-dependent
factor and adds quartic terms.

\paragraph{Two-mode nonlinear switched system.}
The best program is
\begin{align*}
V_0(x_1,x_2) &= 6.80\,x_1^2+0.047\,x_1x_2+5.43\,x_2^2+0.968\,x_1^3x_2+0.596\,x_1^4-10.47\,x_1x_2^3
                +6.67\,x_1^2x_2^2\\
             &\quad+1.089\,x_2^4+1.96\,x_1^2x_2^4+0.058\,x_1^4x_2^2+0.022\,x_2^6,\\
V_1(x_1,x_2) &= 5.86\,x_1^2+0.101\,x_1x_2+5.76\,x_2^2+10.47\,x_1^3x_2+0.676\,x_1^4-1.18\,x_1x_2^3
                +6.67\,x_1^2x_2^2\\
             &\quad+1.109\,x_2^4+2.21\,x_1^4x_2^2+0.074\,x_1^6 .
\end{align*}
Both certificates are polynomials of degree six with the same coefficient of $x_1^2x_2^2$, and their largest
quartic cross terms, $-10.47\,x_1x_2^3$ in $V_0$ and $10.47\,x_1^3x_2$ in $V_1$, have the same magnitude.

\paragraph{Three-mode nonlinear switched system.}
The best program is
\begin{align*}
V_0(x_1,x_2) &= 0.43\,x_1^2+0.44\,x_1x_2+0.63\,x_2^2+2.82\,x_1^2x_2^2\bigl(1+\tanh(2x_1x_2)\bigr)+0.015\,x_1^4,\\
V_1(x_1,x_2) &= 0.72\,x_1^2+0.50\,x_1x_2+0.62\,x_2^2,\\
V_2(x_1,x_2) &= 0.44\,x_1^2+0.85\,x_1x_2+1.90\,x_2^2 .
\end{align*}
Only $V_0$, which defines the reported region, is not quadratic. Its term
$2.82\,x_1^2x_2^2(1+\tanh(2x_1x_2))$ raises $V_0$ where $x_1x_2>0$, which contains the finite-escape region
$x_1x_2\ge1$ of mode~0, and nearly vanishes where $x_1x_2<0$ (Figure~\ref{fig:qualitative}).

\paragraph{Periodically switched linear pair.} 
All eight runs, two periods with four seeds each, find a certificate that is valid for every state. Every proven certificate is quadratic in $x$ with timer-dependent coefficients. For $T = 5$\,s,
the simplest one is
\[
V_1(x, \tau) = e^{0.109\tau - 0.272}\,(2x_1^2 + x_2^2), \qquad V_2(x, \tau) = e^{0.169\tau - 0.422}\,(x_1^2 + 2x_2^2).
\]
This is the classical dwell-time construction. Each quadratic form decays at rate $0.2$ along its own flow, and the slower-growing timer weights absorb the factor of at most $2$ between the two forms at a switch. For $T = 2.2$\,s, below the dwell time of $3.47$\,s, this construction fails. The simplest certificate is
\[
V_q(x, \tau) = e^{0.05\,(T - \tau)}\,\big\|e^{A_q (T - \tau)} x\big\|^2, \qquad
e^{A_q s} = e^{-0.1 s}\Big(\cos(\sqrt{2}\,s)\, I + \tfrac{\sin(\sqrt{2}\,s)}{\sqrt{2}}\,(A_q + 0.1 I)\Big),
\]
the weighted squared norm of the state predicted at the next switch. This prediction is constant along the flow, so $V_q$ decreases at rate $0.05$. At $T \approx \pi/\sqrt{2}$, each mode turns almost exactly half a turn and contracts the Euclidean norm, so the switch condition $\|e^{A_q T}\|^2 = 0.66 \le e^{-0.05 T}$ holds.

\paragraph{Scalar impulsive system with finite escape.} The best program is
\[
V(x, \tau) = \big(0.970\, e^{-2.01\tau} - 0.150\big)\, x^2 ,
\]
which certifies $0.858$ of the exact region of $0.864$. The weight decays slightly faster than $x^2$ grows along the linearized flow, and its negative offset leaves room for the cubic term. The impulse condition is nearly tight, with $V(0.5x, 0) = V(x, T) = 0.205\,x^2$ to three digits.

\paragraph{Impulsively damped Duffing oscillator.} The best program is
\begin{align*}
V(x, \tau) ={}& \big(1 + 0.0002\,\tau + 0.001\,\tau^2\big)\, x_1^2
  + \big(1.30 + 0.058\,\tau - 0.441\,\tau^2 - 0.262\,\tau^3\big)\, x_1 x_2 \\
&+ \big(1.80 - 1.87\,\tau + 0.545\,\tau^2\big)\, x_2^2
  + 0.187\, x_1^4 + 0.654\, x_1^2 x_2^2 + 0.167\, x_2^4 \\
&- 0.05\, x_1^6 - 0.1\, x_1^2 x_2^4 - 0.5\,(\tau - 0.5)^2\, x_1^4 x_2^2 .
\end{align*}
The timer acts mainly through the terms in $x_2$. Over one hold, the weight of $x_2^2$ falls from $1.80$ to $0.473$ and the weight of $x_1 x_2$ from $1.30$ to $0.657$. These drops cover the impulse $x_2^+ = 0.5\,x_2$, which scales the two terms by $0.25$ and $0.5$. The certified region of $2.38$ exceeds the area $1.89$ inside the separatrices, so it contains states from which the flow alone escapes and which only the impulses bring back.

\paragraph{Scalar impulsive system with non-polynomial flow.} The best program, found in the first or second generation by all four seeds, is
\[
V(x, \tau) = e^{-2.012\,\tau}\, \tanh^2(x/2),
\]
which certifies $1.954$ of the exact region of $1.997$ (98\%). The function $\tanh(x/2)$ is the coordinate in which the flow $\dot x = \sinh x$ becomes linear, $\tanh(x(t)/2) = \tanh(x(0)/2)\, e^{t}$. The certificate therefore decreases along the flow at exactly the rate $2.012 - 2 = 0.012$, just above the margin $\kappa = 0.01$.

\paragraph{Impulsively damped pendulum.} The best program combines 17 terms in $\omega$, $\sin\theta$, $1 - \cos\theta$, and $\theta$, with coefficients that are polynomials in $\tau$. With $P = 1 - \cos\theta$ and $S = \sin\theta$, it is
\begin{align*}
V(\theta, \omega, \tau) ={}& \big(1.664 + 0.050\,\tau - 0.003\,\tau^2 + 0.005\,\tau^3 + 0.005\,\tau^4\big)\,P
  + 0.010\,P^3 + 0.032\,P^4 \\
&+ \big(1.170 - 0.614\,\tau + 0.005\,\tau^2\big)\,\omega^2
  + \big(0.333 + 0.156\,\tau - 0.351\,\tau^2\big)\,\omega S \\
&+ \big(0.239 - 0.020\,\tau + 0.010\,\tau^2\big)\,P^2
  + \big(0.207 - 0.031\,\tau - 0.066\,\tau^2\big)\,\omega^2 P \\
&+ \big(0.115 + 0.033\,\tau + 0.053\,\tau^2\big)\,\omega P
  + \big(0.008 + 0.017\,\tau + 0.0006\,\tau^2\big)\,\omega^2 S \\
&+ \big(0.180 - 0.177\,\tau\big)\,\omega P S
  - \big(0.041 + 0.054\,\tau\big)\,\omega P^2
  - \big(0.025 - 0.010\,\tau\big)\,\omega^2 P S \\
&+ 0.119\,\theta\,\omega P
  + 0.017\,\omega^2 P^3
  + 0.010\,\omega P^2 S
  - 0.007\,\theta\,\omega
  + 0.003\,\omega^2 P^2 .
\end{align*}
Its core is a weighted pendulum energy, $1.664\,P + 1.170\,\omega^2$ just after an impulse. As for the Duffing
oscillator, the weight of $\omega^2$ falls over the hold, here to $0.56$, which covers the impulse
$\omega^+ = 0.5\,\omega$ ($1.17 \times 0.25 = 0.29$).

\paragraph{Switched system under arbitrary switching.}
The best common certificate is
\begin{align*}
V(x_1,x_2) &= 0.988\,x_1^2+0.815\,x_1x_2+1.115\,x_2^2+0.356\,x_1^4+0.879\,x_1^3x_2\\
           &\quad+1.801\,x_1^2x_2^2+0.360\,x_1x_2^3+0.423\,x_2^4-0.25\,x_1^4x_2^2 .
\end{align*}
It adds quartic terms and one negative sixth-degree term to a quadratic form.

\paragraph{Car tracking control under arbitrary switching (lateral model).}
The best program, one controller and one certificate for both road conditions, is
\begin{align*}
\delta &= -0.900\,y_e-5.10\,\psi_e-0.911\,r-2.981\,\beta-0.12\,r^3-0.60\tanh(\psi_e+\beta),\\
V(y_e,\psi_e,r,\beta) &= 0.174\,y_e^2+1.006\,y_e\psi_e+0.039\,y_er+0.377\,y_e\beta+2.638\,\psi_e^2\\
     &\quad+0.209\,\psi_er+2.226\,\psi_e\beta+0.054\,r^2-0.049\,r\beta+1.440\,\beta^2\\
     &\quad+0.025\,y_e^4+0.005\,r^4+0.028\,y_e^2\psi_e^2+0.015\,y_e^2\beta^2\\
     &\quad+0.04\,y_e^3(\psi_e+\beta)+0.02\,y_e^2(\psi_e+\beta)^2+0.014\,\psi_e^2\beta^2 .
\end{align*}
The policy adds a cubic yaw-rate term and a saturated feedback on $\psi_e+\beta$, the angle that drives the lateral
error through $\dot y_e=v\sin(\psi_e+\beta)$, to a linear law. The certificate adds quartic terms to a full
quadratic form, two of them in $\psi_e+\beta$.

\paragraph{Car tracking control under arbitrary switching (full model).}
The best program is one controller for both road conditions:
\begin{align*}
\omega_\delta &= -1.0\,y_e-5.757\,\delta-9.857\,\psi_e-1.415\,r-3.942\,\beta,\\
a &= -3.162\,x_e-4.040\,v_e+5.0\,(\psi_e+\beta)^2-2.0\,r\,(\psi_e+\beta),
\end{align*}
with a purely quadratic common certificate $V(x)=x^\top Px$ in $x=(x_e,y_e,\delta,v_e,\psi_e,r,\beta)$. Its largest
terms are $2.641\,x_e^2$, $1.816\,x_ev_e$, $1.043\,\delta^2$, $1.939\,\delta\psi_e$, $2.137\,\psi_e^2$,
$1.576\,\psi_e\beta$, $0.714\,\beta^2$, $0.513\,y_e\psi_e$, $0.379\,v_e^2$, $0.325\,\psi_er$, $0.226\,y_e\delta$,
$0.184\,r\beta$, $0.153\,y_e\beta$, $0.051\,y_e^2$, and $0.036\,r^2$; the other 13 cross terms have coefficients of
at most $0.03$ in magnitude. The steering rate follows a linear law, and the acceleration adds two second-order terms to a linear feedback of the longitudinal errors: the squared course angle, $5.0\,(\psi_e+\beta)^2$, and its product with the yaw rate, $-2.0\,r\,(\psi_e+\beta)$. Since $V$ is quadratic,
$\mathcal{S}_{\rho^\star}$ is an ellipsoid inside $\mathcal{D}$, and its analytic volume 
agrees with the sampled estimate to within $1\%$. Inside $\mathcal{S}_{\rho^\star}$, neither input reaches its limit of 12 ($|\omega_\delta|\le1.85$, $|a|\le2.2$). Section~\ref{app:best-car-sim} compares this
controller in simulation with the controller of \citet{pmlr-v211-meng23a}.

\subsection{Simulation Comparison on the Car Tracking under Arbitrary Switching}\label{app:best-car-sim}

The certificate of the full car model guarantees that every trajectory starting in
$\mathcal{S}_{\rho^\star}$ converges to the reference, whatever the sequence of road conditions. To show what this
guarantee means in closed loop, we simulate our best program for this model next to the controller of
\citet{pmlr-v211-meng23a}, the learned baseline of this benchmark.

\paragraph{Baseline.}
\citet{pmlr-v211-meng23a} train a neural controller together with a neural control Lyapunov function and estimate the
region of attraction by sampling: a start counts as stable if, along a one-second trajectory, the learned certificate
decreases by at least $1\%$ per step or is below $0.1$ at its start and at its end. Neither the controller nor the certificate is formally
verified. Their controller receives the road condition $\mu$ as an input and has the form
$u=0.7\,\mathrm{clip}_{12}\bigl(-K(\mu,v_{\mathrm{ref}})\,x\bigr)+0.3\cdot12\tanh\bigl(\mathrm{NN}(x,\mu,v_{\mathrm{ref}},
w_{\mathrm{ref}})\bigr)$, where the gain $K$ is the output of a second network. We use their released model of the car
experiment (the jointly fine-tuned controller). We reimplemented their dynamics and networks and loaded the released
weights, and the reimplementation reproduces the results obtained with their code.

\paragraph{Simulation setup.}
Both controllers act on the full 7D model described in Appendix~\ref{app:dynamics} following the implementation of \citet{pmlr-v211-meng23a}: explicit
Euler steps of $\Delta t=0.01$~s, a straight reference at $v_{\mathrm{ref}}=10$~m/s, and both inputs clipped at 12.
Each run lasts 30~s. We test three road conditions: dry road throughout, ice throughout, and irregular switching
between the two. In the switching case, the time spent on each surface is drawn at random between 0.05~s and 3~s
(log-uniformly, with a fixed seed), starting on ice, which gives 44 switches in 30~s. The short dwell times make this
case demanding, since switching faster than the closed-loop transients can destabilize a switched system even when
every mode is stable on its own. Their controller is told the current road condition at every step; ours is not. Both
controllers start from the same 100 initial states in every condition. Each start is a random direction in the 7D
error space, scaled so that these starts cover the certified region $\mathcal{S}_{\rho^\star}$ and most of them are close to the boundary.

\begin{figure}[t]
\centering
\includegraphics[width=0.8\linewidth]{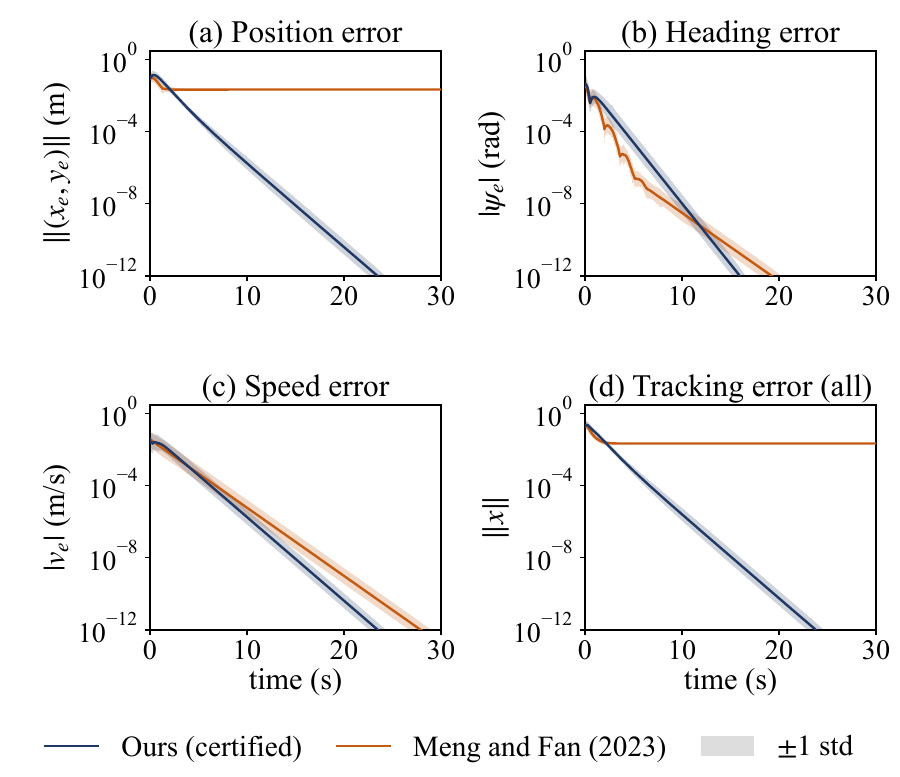}
\caption{Our best certified controller and the controller of \citet{pmlr-v211-meng23a} on the full car model on dry road,
from 100 initial states in our certified set: (a)~position error, (b)~heading error, (c)~speed error, and (d)~norm
of the full error state $x=(x_e,y_e,\delta,v_e,\psi_e,r,\beta)$. Lines are geometric means over the starts, and
bands span $\pm$ one standard deviation of the logarithm. All vertical axes are logarithmic.}
\label{fig:car-dry}
\end{figure}

\begin{figure}[t]
\centering
\includegraphics[width=0.8\linewidth]{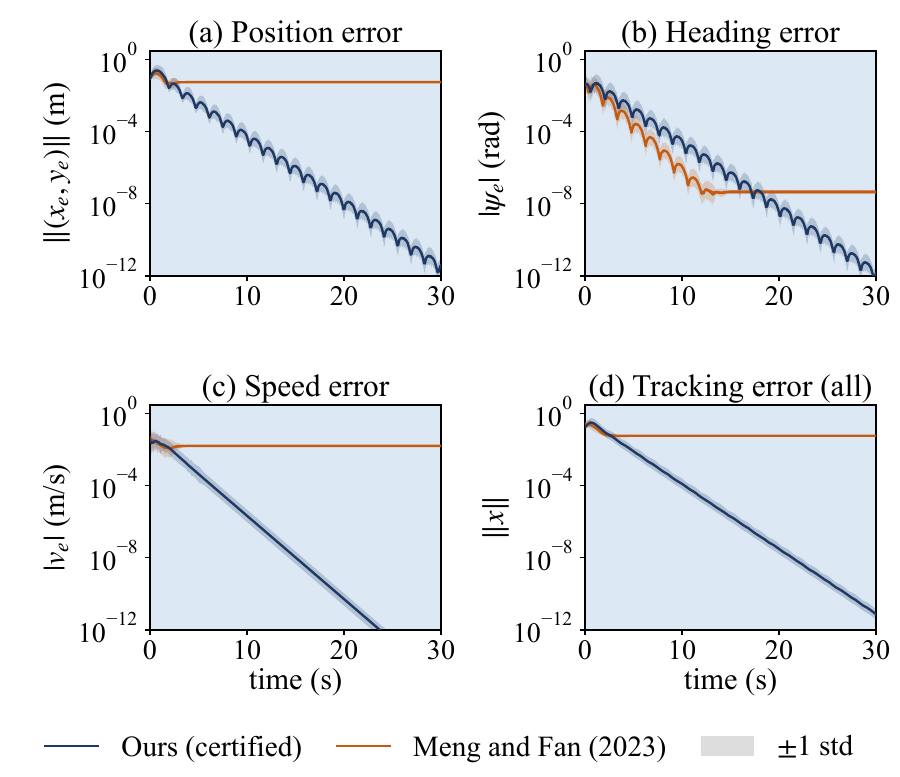}
\caption{As in Figure~\ref{fig:car-dry}, on ice throughout.}
\label{fig:car-ice}
\end{figure}

\begin{figure}[t]
\centering
\includegraphics[width=0.8\linewidth]{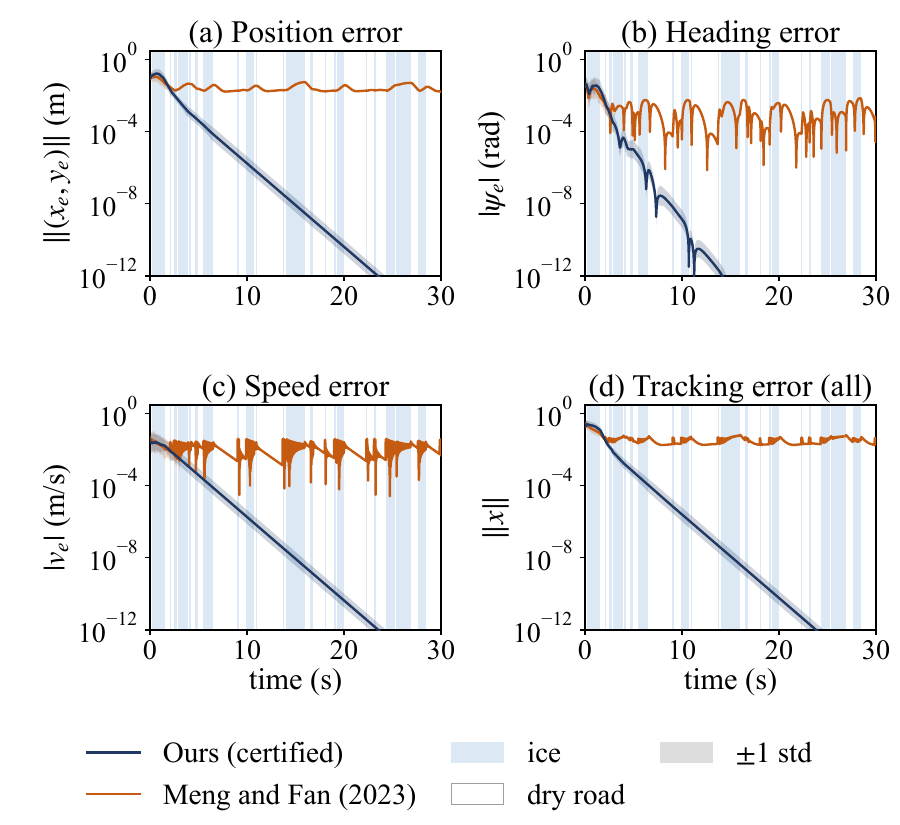}
\caption{As in Figure~\ref{fig:car-dry}, with the road switching irregularly between dry road and ice (shaded). Their
controller is told the road condition, and ours is not.}
\label{fig:car-mixed}
\end{figure}

\paragraph{Visualization.}
Figures~\ref{fig:car-dry}, \ref{fig:car-ice}, and~\ref{fig:car-mixed} show one road condition each. The four panels
show (a)~the position error $\|(x_e,y_e)\|$, the distance between the car and the reference point; (b)~the heading
error $|\psi_e|$; (c)~the speed error $|v_e|$; and (d)~the norm $\|x\|$ of the full error state
$x=(x_e,y_e,\delta,v_e,\psi_e,r,\beta)$, which combines position, angle, and velocity errors. The vertical axes are
logarithmic, so exponential convergence appears as a straight descending line and a persistent offset as a horizontal
one. For each controller, the line is the geometric mean of the error over the 100 starts (the mean of its
logarithm), and the band spans one standard deviation of the logarithm. A band of constant width means that all starts
converge at the same rate, and a band that shrinks to a line means that all starts end in the same state.

\paragraph{Results.}
In all three conditions, every error of our closed loop decays exponentially, and $\|x\|$ is below $10^{-7}$ after
20~s from every start, although our controller never observes the road condition. On ice, where the tires produce
less lateral force, the decay is slower and oscillatory. The irregular switching does not disturb it, as the common
certificate guarantees. The controller of \citet{pmlr-v211-meng23a} does not vanish at the origin, $u(0)=(0.39,-2.33)$ on
dry road and $(2.78,2.45)$ on ice, so its closed loop does not return to the reference. From all 100 starts, its
trajectories converge to the same offset, which depends only on the road, so its bands shrink to a line within a few
seconds.
\begin{itemize}
\item \emph{Dry road} (Figure~\ref{fig:car-dry}): its heading and speed errors converge, but it comes to rest with a
position error of 2.2~cm (1.4~cm lateral and 1.7~cm longitudinal).
\item \emph{Ice} (Figure~\ref{fig:car-ice}): it stays 5.7~cm from the reference, and its acceleration switches between
about $+3.3$ and $-3.3$~m/s$^2$ at every step, so the speed error oscillates by $\pm0.016$~m/s.
\item \emph{Irregular switching} (Figure~\ref{fig:car-mixed}): its resting point moves with every change of road. Over
the last 10~s, its position error stays between 1.7 and 5.3~cm, its speed error reaches 0.04~m/s, and its heading
error reaches 0.007~rad.
\end{itemize}
Their controller is faster at first. It reaches $\|x\|<0.1$ sooner from 87, 97, and 93 of the 100 starts on dry
road, on ice, and under switching, with median times of 0.61, 1.54, and 1.04~s against our 1.00, 2.06, and 1.66~s.
It uses the full steering-rate range ($|\omega_\delta|$ up to 12~rad/s), whereas ours never exceeds 1.6~rad/s.

\paragraph{Analysis.}
The two controllers differ in what their certificates require. Our interface requires $\pi(0)=0$, and the verified
decrease condition holds everywhere in $\mathcal{S}_{\rho^\star}$ outside a box of $10^{-3}$ of the domain around the
origin, so the reference is an equilibrium of the closed loop and attracts every trajectory from
$\mathcal{S}_{\rho^\star}$ under arbitrary switching. The sampled criterion of \citet{pmlr-v211-meng23a} accepts any
trajectory whose learned certificate is below 0.1 at its start and at its end, so a small steady offset is not
penalized, and nothing makes
the reference an equilibrium. Their controller trades this exactness for faster transients and much larger inputs.

\end{document}